\documentclass[10pt,twocolumn,letterpaper]{article}

\usepackage[pagenumbers]{cvpr} 

\usepackage{amsmath,amsfonts,bm}

\def\1{\bm{1}}

\DeclareMathAlphabet{\mathsfit}{\encodingdefault}{\sfdefault}{m}{sl}
\SetMathAlphabet{\mathsfit}{bold}{\encodingdefault}{\sfdefault}{bx}{n}

\definecolor{cvprblue}{rgb}{0.21,0.49,0.74}
\usepackage[pagebackref,breaklinks,colorlinks,allcolors=cvprblue]{hyperref}
\usepackage{multirow}
\usepackage{booktabs}
\usepackage{colortbl}
\usepackage{tabularx}
\usepackage[most]{tcolorbox}

\def\confName{CVPR}
\def\confYear{2027}

\title{Beyond Isolated Speedups: Agentic Co-Optimization for VLM Inference}

\author{%
  Xinqing Li\textsuperscript{1}, Xu Zhang\textsuperscript{1},
  Xindong Zhang\textsuperscript{2}, Yu-Huan Wu\textsuperscript{3}, \\
  Ming-Ming Cheng\textsuperscript{1,5,6}, Lei Zhang\textsuperscript{4},
  Yun Liu\textsuperscript{1,5,6,\textdagger}\\[4pt]
  \textsuperscript{1} VCIP, College of Computer Science, Nankai University\\
  \textsuperscript{2} OPPO Research Institute \qquad
  \textsuperscript{3} A*STAR \qquad \textsuperscript{4} Hong Kong Polytechnic University\\
  \textsuperscript{5} Academy for Advanced Interdisciplinary Studies, Nankai University\\
  \textsuperscript{6} Nankai International Advanced Research Institute, Shenzhen Futian
}

\begin{document}
\maketitle
\begin{NoHyper}
  \renewcommand{\thefootnote}{\textdagger}
  \footnotetext{Corresponding author.}
\end{NoHyper}
\begingroup
\patchcmd{\endabstract}{\vspace*{12pt}}{}{}{}
\begin{abstract}
Vision-language model (VLM) inference can be accelerated through visual-token reduction, structured pruning, quantization, and runtime optimization. However, optimizations effective in isolation may violate quality constraints or fail to deliver end-to-end (E2E) speedups when combined. Architectural heterogeneity, dependencies, and costly evaluation complicate joint optimization. We introduce \textbf{Agent4FastVLM}, a skill-centric agentic framework for quality-constrained VLM compression and deployment. The agent inspects model interfaces, adapts and repairs optimization skills, and accumulates validated adaptations and execution evidence for across architectures. \textbf{Evidence-Guided Stagewise Search (ESS)} screens candidates using quality, compatibility, and hardware evidence, reducing search costs through task-level early rejection and verified artifact reuse. When independently qualified optimizations violate quality constraints after composition, \textbf{Composition-Aware Paired Recovery (CPR)} jointly restores FFN capacity and visual tokens using composition-level quality feedback. \textbf{Closed-Loop Deployment Refinement (CDR)} then refines runtime and key--value (KV) cache settings through hardware measurements and full-suite quality validation. Ablations demonstrate improved search efficiency and quality recovery, while standalone and naive-composition comparisons expose the limits of isolated speedups. Across seven VLM families and three GPU architectures, Agent4FastVLM achieves up to $7.82\times$ E2E speedup while satisfying a 95\% mean quality-retention constraint across five benchmarks. The code will be released.
\end{abstract}
\endgroup
\section{Introduction}
\label{sec:introduction}
\begin{figure}
    \centering
    \includegraphics[width=\columnwidth]{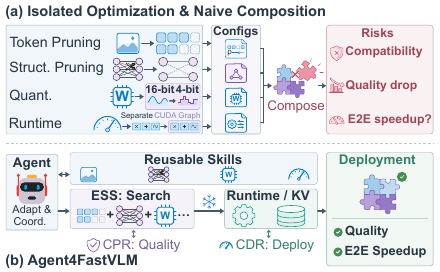}
\caption{\textbf{Motivation of Agent4FastVLM:}
isolated optimization vs. skill-centric co-optimization for VLM inference.}
\label{fig:motivation}
\vspace{-.15in}
\end{figure}

Efficient inference of vision-language models (VLMs) requires reducing latency while preserving task quality. Existing approaches target visual-token reduction~\citep{chen2024image,shang2025llava}, structured pruning~\citep{ma2023llm,xia2024sheared}, quantization~\citep{frantar2023gptq,wang2024q}, and runtime optimization~\citep{kwon2023efficient,zheng2024sglang}. However, these techniques are not independent: optimizations effective in isolation may interact unfavorably when combined. Structured pruning alters operator dimensions and layer-wise importance, complicating subsequent quantization~\citep{zhou2025qpruner}, while attention-based visual-token pruning may hinder runtime acceleration due to intermediate attention dependencies and in-decoder token compaction~\citep{xiong2026prune2drive}. Moreover, independently quality-feasible optimizations may violate quality constraints after composition, and reduced computation does not necessarily translate into end-to-end (E2E) acceleration on target hardware. Exhaustively evaluating such combinations incurs substantial reconstruction, calibration, and evaluation costs. These challenges motivate dependency-aware co-optimization under explicit quality constraints and limited search budgets, guided by measured E2E performance.

Automating such co-optimization across heterogeneous VLMs requires more than selecting optimization configurations. Recent work has explored LLM-guided visual-token pruning policies~\citep{liu2026ai4ai} and agent-coordinated acceleration for video generation~\citep{li2026sol}, highlighting the potential of agentic optimization. However, VLM architectures differ in visual preprocessing, token layouts, decoder structures, and runtime interfaces~\citep{bai2025qwen3,wu2024deepseek}. Consequently, an optimization skill may fail to execute on a new architecture before its quality or latency can be evaluated. Addressing these challenges requires model-specific skill adaptation and execution repair, while retaining validated adaptations and execution evidence enables their reuse across optimization tasks.

To this end, we introduce \textbf{Agent4FastVLM}, a skill-centric agentic framework for quality-constrained VLM inference co-optimization (Fig.~\ref{fig:motivation}). The agent adapts optimization skills to model-specific interfaces, repairs execution failures, and retains validated adaptations and execution evidence for reuse. \textbf{Evidence-Guided Stagewise Search (ESS)} uses quality, compatibility, and hardware evidence to screen candidates and construct dependency-aware combinations with verified artifact reuse. Since independently qualified optimizations may violate quality constraints after composition, \textbf{Composition-Aware Paired Recovery (CPR)} uses composition-level quality feedback to jointly restore FFN capacity and visual tokens within a bounded search budget. Once a quality-feasible combination is identified, \textbf{Closed-Loop Deployment Refinement (CDR)} refines runtime and key--value (KV) cache settings through hardware measurements and full-suite quality validation, measuring the resulting E2E inference performance.

Across seven VLM families and three GPU architectures, Agent4FastVLM achieves $2.38\times$--$7.82\times$ E2E inference speedups while meeting the 95\% mean quality-retention constraint across five benchmarks. Comparisons with standalone and naively combined optimizations, and ablations, demonstrate the benefits of coordinated compression and deployment. Our contributions are threefold:

\begin{itemize}
\item We introduce \textbf{Agent4FastVLM}, a skill-centric agentic framework that adapts and extends optimization skills across heterogeneous VLMs, retaining validated adaptations and execution evidence for reuse.
 
\item We develop \textbf{ESS} for evidence-guided screening and dependency-aware composition, and \textbf{CPR} for budget-bounded recovery of quality-feasible configurations.

\item We propose \textbf{CDR}, a hardware-aware refinement loop that optimizes runtime and KV-cache settings with full-suite quality validation to realize E2E acceleration.
\end{itemize}

\section{Related Work}
\subsection{Efficient VLM Inference}
Existing methods improve VLM inference efficiency at the representation, model, and system levels. Visual-token pruning and merging reduce the number of visual tokens processed by language-model layers~\citep{chen2024image,shang2025llava,zhang2025sparsevlm}. Model compression employs pruning to remove or sparsify redundant weights and structures~\citep{frantar2023sparsegpt,ma2023llm,ashkboos2024slicegpt}, while low-bit quantization reduces model storage and memory traffic~\citep{frantar2023gptq,lin2024awq,xiao2023smoothquant}. At the system level, serving frameworks such as vLLM~\citep{kwon2023efficient} and SGLang~\citep{zheng2024sglang} improve memory management and execution scheduling. Although these techniques address different inference bottlenecks, their realized E2E gains depend on model architecture, operator shapes, and runtime support. Together, they provide complementary opportunities for joint compression and deployment optimization.

\subsection{Joint Compression Optimization}
While individual compression techniques have been extensively studied, recent work increasingly explores their interactions through joint optimization. Earlier studies investigated hardware-aware joint search and quantization-aware structured pruning~\citep{wang2020apq,qu2025automatic}. For VLMs, recent methods coordinate parameter sparsity with visual-token reduction~\citep{wang2025corematching,wu2026collaborative} or low-bit quantization with token selection~\citep{li2026towards,jing2026p4q}. However, optimizing specific compression combinations does not necessarily ensure cross-architecture compatibility, quality preservation after composition, or E2E acceleration on target hardware. Agent4FastVLM addresses these challenges through reusable skill adaptation, composition-aware quality recovery, and hardware-guided deployment refinement, extending joint compression to quality-constrained E2E co-optimization.

\subsection{Agents for Inference Optimization}
Recent work explores agent-driven optimization at the policy and system levels. AutoPrune~\citep{liu2026ai4ai} uses LLM-guided search over reusable operations to design visual-token pruning policies. At the system level, Sol~\citep{li2026sol} coordinates specialized agents to accelerate video diffusion models, relying on human feedback to assess perceptual quality. However, human-in-the-loop evaluation is difficult to scale to VLM optimization, where verifying the correctness of responses across diverse tasks requires task-specific criteria and manual effort. Heterogeneous VLM architectures introduce compatibility challenges that complicate the reuse of optimization skills. Agent4FastVLM addresses these challenges by adapting, validating, and accumulating reusable optimization skills, while leveraging benchmark-based quality feedback and hardware measurements to guide compression, quality recovery, and deployment.

\section{Method}
\label{sec:method}

\begin{figure*}[t]
    \centering
    \includegraphics[width=\linewidth]{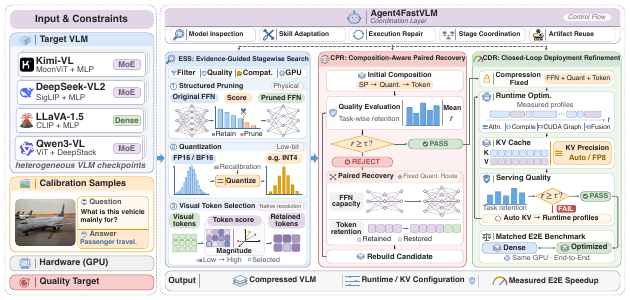}
    \caption{\textbf{Overview of Agent4FastVLM.}
    The agent adapts and reuses optimization skills, coordinating evidence-guided search (ESS), composition-aware quality recovery (CPR), and hardware-aware deployment refinement (CDR).}
    \label{fig:framework}
\end{figure*}

\subsection{Overview and Problem Formulation}
\label{subsec:31_problem_formulation}
Since model compression and serving configurations jointly affect quality and latency, we formulate VLM optimization at the deployment level. Given a pretrained VLM $M$ and target hardware $H$, let $c=(s,q,\rho,r,k)$ denote a configuration, where $s$, $q$, and $\rho$ specify structured pruning, weight quantization, and visual-token retention, respectively, while $r$ and $k$ represent runtime and KV-cache settings. Our objective is to minimize measured E2E inference latency subject to quality and execution-compatibility constraints:
\begin{equation}
    \label{eq:ret}
    \min_{c\in \mathcal{C}(M,H)} T(M_c,H),\ \text{s.t.}\ R(c) = \frac{1}{N} \sum_{b=1}^{N} \frac{S_b(M_c)}{S_b(M)} \geq \tau,
\end{equation}
where $M_c$ denotes the deployed VLM under configuration $c$, $\mathcal{C}(M,H)$ contains configurations executable on $H$, and $S_b$ is the score on benchmark $b$. The quality retention $R(c)$ averages the $N$ task-wise score ratios with equal weights, and $\tau$ denotes the minimum acceptable mean retention.

As illustrated in Fig.~\ref{fig:framework}, Agent4FastVLM coordinates VLM inference optimization through reusable skills. Since decoder structures, visual-token layouts, and runtime interfaces differ across architectures, applying these skills requires model-specific adaptation. The agent inspects the target model, adapts or extends the relevant skills, and diagnoses and repairs execution incompatibilities. This process accumulates validated skill adaptations and execution evidence for subsequent reuse, while verified model artifacts support efficient downstream composition.

The agent coordinates three stages of co-optimization. ESS screens optimization candidates using quality, compatibility, and hardware evidence, then constructs dependency-aware combinations while reusing verified artifacts. Since passing individual screens does not guarantee composition-level quality, CPR jointly restores FFN capacity and visual tokens using quality feedback within a bounded search budget. Finally, CDR refines runtime and key--value (KV) cache settings while keeping the selected compressed model fixed. Hardware measurements guide deployment refinement, while full-suite quality validation ensures feasibility before measuring E2E performance on the target hardware.

\subsection{Evidence-Guided Stagewise Search}
\label{subsec:32_ess}
Exhaustively exploring compression combinations incurs substantial construction and evaluation costs. To reduce this overhead, ESS screens structured pruning, visual-token reduction, and quantization candidates using preliminary quality, compatibility, and hardware evidence. Task-level early rejection further avoids unnecessary evaluation when a candidate can no longer satisfy the quality constraint. The agent then composes screened candidates according to their dependencies, reusing validated skills and artifacts while separately verifying composition-level feasibility.

For structured pruning, preserving task quality while maintaining hardware-efficient operator dimensions is challenging. ESS uses a reusable pruning skill to rank FFN channels by activation statistics and projection weights. Given a gated FFN, let $a_{\ell j}$ denote the post-gated activation of channel $j$ in layer $\ell$, and $\mathbf{w}_{\ell j}$ its output-projection column. Channel importance is estimated as
\begin{equation}
    I_{\ell j} =
    \|\mathbf{w}_{\ell j}\|_2
    \sqrt{
        \frac{1}{|\mathcal{Z}|}
        \sum_{z\in\mathcal{Z}}
        \mathbb{E}_z[a_{\ell j}^{2}]
    },
    \label{eq:channel_importance}
\end{equation}
where $\mathcal{Z}$ includes visual prefill, text prefill, and decoding. To balance channel importance with hardware efficiency, ESS profiles channel-group-aligned FFN widths on the target GPU and evaluates admissible layer-wise reductions using the normalized marginal pruning cost
\begin{equation}
    C_{\ell}(w,w') =
    \frac{
        \sum_{j\in\mathcal{R}_{\ell}(w,w')} I_{\ell j}
    }{
        \Delta P_{\ell}(w,w')
        \sum_j I_{\ell j}
    },
    \label{eq:pruning_cost}
\end{equation}
where $\mathcal{R}_{\ell}(w,w')$ denotes the channels removed when reducing layer $\ell$ from width $w$ to $w'$, and $\Delta P_{\ell}(w,w')$ is the corresponding number of removed FFN projection parameters. ESS greedily selects the lowest-cost admissible reduction to construct a progressive pruning path. Each candidate is physically pruned by slicing FFN projections and screened for quality and execution validity. Validated pruning artifacts are retained for subsequent composition.

Attention-based visual-token pruning often relies on intermediate decoder attention scores, whose extraction may conflict with optimized attention backends~\citep{dhouib2025pact,zhang2025beyond,xiong2026prune2drive}. To avoid this dependency and facilitate runtime acceleration, ESS selects post-encoder visual features based on their magnitudes before decoding. Given $L$ selectable visual features $\{\mathbf{z}_i\}_{i=1}^{L}$ partitioned into $G$ nonempty spatial regions, the magnitude score and retention budget are
\begin{equation}
    u_i = \|\mathbf{z}_i\|_2,\
    K(\rho) =
    \min\left\{
        L,\max\left(\lceil\rho L\rceil,G\right)
    \right\}.
    \label{eq:token_selection}
\end{equation}
To maintain spatial coverage, ESS retains the highest-scoring feature from each region and fills the remaining budget by global magnitude ranking. Selected features are restored to their original spatial order, while model-specific adaptations preserve required layout tokens and positional alignment. Candidate retention ratios undergo independent quality and execution screening before composition.

After screening, ESS applies structured pruning, quantization, and token selection. Given the independently selected quantization route $q^\star$, the resulting configurations are
\begin{equation}
    \begin{aligned}
        P_i &= \mathcal{P}_{s_i}(M),\\
        A_i &= \mathcal{Q}_{q^\star}
        \big(P_i;\operatorname{Cal}(P_i,D_{\mathrm{cal}})\big),\\
        M_{i,j} &= \mathcal{T}_{\rho_j}(A_i),
    \end{aligned}
    \label{eq:dependency_composition}
\end{equation}
where $P_i$ is the physically pruned model, $\operatorname{Cal}(P_i,D_{\mathrm{cal}})$ collects calibration statistics using data $D_{\mathrm{cal}}$, and $A_i$ is the resulting quantized artifact. $\mathcal{T}_{\rho_j}$ applies visual-token selection during inference. Different token-retention configurations can reuse the same $A_i$ after verifying its parent identity and integrity, avoiding redundant quantization and reconstruction. CPR subsequently evaluates composition-level quality and performs bounded recovery when necessary.

\subsection{Composition-Aware Paired Recovery}
\label{subsec:33_cpr}
After ESS screening, individually qualified optimizations may violate quality constraints when combined. Exhaustively exploring FFN-pruning and visual-token retention combinations incurs reconstruction and evaluation costs. CPR addresses this challenge through a deterministic, budget-bounded recovery path that jointly restores FFN capacity and visual tokens, using composition-level quality feedback to determine when recovery is needed.

Let $\mathcal{S}=\{s_0,\ldots,s_{m-1}\}$ and $\mathcal{V}=\{\rho_0,\ldots,\rho_{n-1}\}$ denote ESS-screened FFN-pruning and visual-token retention configurations, ordered by decreasing FFN parameter removal and increasing token retention, respectively. With $q^\star$ fixed, CPR starts from the most aggressive pair $(s_0,\rho_0)$ and advances along a deterministic path after each validated composition-level quality rejection:
\begin{equation}
    (i_t,j_t)=
    \big(\min(t,m-1),\,\min(t,n-1)\big),
    \label{eq:paired_recovery}
\end{equation}
where $t=0,\ldots,\max(m,n)-1$ indexes the recovery steps. CPR relaxes both dimensions together while alternatives remain available; once one reaches its least aggressive setting, recovery continues along the other.

Each candidate undergoes execution and composition-level quality validation. A verified quality rejection triggers recovery, while execution failures are handled separately. The first configuration meeting the full-suite quality constraint $R(c)\geq\tau$ proceeds to deployment refinement.

Instead of exhaustively exploring all $mn$ pruning--token combinations, CPR follows a single paired recovery path. Given a budget of $B$ candidate attempts, the search satisfies
\begin{equation}
    N_{\mathrm{CPR}}
    \leq \min\left(B,\max(m,n)\right),
    \label{eq:cpr_complexity}
\end{equation}
thus avoiding costly exhaustive enumeration.

\subsection{Closed-Loop Deployment Refinement}
\label{subsec:34_cdr}
A quality-feasible compressed model does not necessarily deliver E2E acceleration, as runtime execution and KV-cache settings can affect both latency and task quality. CDR addresses this deployment challenge through hardware-guided refinement while keeping the CPR-selected compression configuration fixed. It profiles runtime alternatives involving attention backends, compilation, CUDA Graphs, and kernel fusion, followed by KV-cache optimization under the selected runtime. Hardware measurements guide configuration selection, while validated runtime profiles and execution evidence are retained for reuse.

CDR integrates full-suite quality feedback into deployment refinement rather than treating it as a final check. If a configuration violates $R(c)\geq\tau$, CDR first restores automatic KV-cache precision and then considers profiled runtime alternatives without altering the compressed model. This continues until a quality-feasible configuration is found or the alternatives are exhausted. The validated configuration is then benchmarked against the original Dense model on the same GPU, using matched inputs and generation settings to measure its realized E2E speedup.

\section{Experiments}
\label{sec:experiments}

\begin{table*}[t]
\centering
\caption{Quality retention and E2E inference speedup of Agent4FastVLM. Token Red. denotes the nominal reduction of selectable visual tokens, and FFN Pruned denotes the fraction of original decoder FFN parameters removed. $\dagger$ denotes an MoE-based model.}
\label{tab:main_results}

\small
\renewcommand{\arraystretch}{1.08}
\setlength{\tabcolsep}{2.5pt}

\begin{tabular}{@{}clcccrrrrrrr@{}}
\toprule
\multirow{2}{*}{Hardware}
& \multirow{2}{*}{Model}
& \multicolumn{2}{c}{Pruning (\%)}
& \multirow{2}{*}{KV}
& \multicolumn{6}{c}{Quality Retention (\%)}
& \multirow{2}{*}{Speedup} \\
\cmidrule(lr){3-4}
\cmidrule(lr){6-11}
& & Token Red. & FFN Pruned & 
& ChartQA & MMStar & TextVQA & DocVQA & POPE & Mean & \\
\midrule

\multirow{5}{*}{\rotatebox[origin=c]{90}{RTX 4090}}
& Qwen3-VL-4B
& 20.00 & 19.88 & Auto
& 95.08 & 93.21 & 91.35 & 98.90 & 98.47
& 95.40 & 2.89$\times$ \\

& LLaVA-1.5-7B
& 15.00 & 14.93 & FP8
& 93.97 & 103.91 & 91.66 & 88.42 & 99.95
& 95.58 & 3.26$\times$ \\

& GLM-4.6V-Flash
& 15.00 & 5.00 & Auto
& 95.85 & 100.15 & 95.32 & 98.45 & 99.83
& 97.92 & 2.47$\times$ \\

& Llama-3.2-11B-Vision
& 40.00 & 5.00 & Auto
& 120.43 & 70.70 & 98.29 & 94.96 & 111.61
& 99.20 & 2.38$\times$ \\

& DeepSeek-VL2-Small$^{\dagger}$
& 40.00 & 24.47 & Auto
& 119.33 & 94.71 & 95.15 & 95.75 & 101.80
& 101.35 & 4.11$\times$ \\

\midrule

\multirow{4}{*}{\rotatebox[origin=c]{90}{A800}}
& Kimi-VL-A3B$^{\dagger}$
& 25.00 & 23.62 & Auto
& 92.22 & 103.38 & 91.31 & 91.96 & 100.59
& 95.89 & 4.90$\times$ \\

& InternVL3.5-20B-A4B$^{\dagger}$
& 5.00 & 5.00 & Auto
& 93.82 & 96.64 & 95.79 & 92.64 & 99.68
& 95.71 & 4.69$\times$ \\

& DeepSeek-VL2$^{\dagger}$
& 20.00 & 42.66 & Auto
& 93.25 & 87.90 & 99.10 & 96.09 & 99.76
& 95.22 & 7.82$\times$ \\

& Qwen3-VL-30B-A3B$^{\dagger}$
& 10.00 & 24.31 & Auto
& 94.20 & 96.87 & 93.75 & 98.00 & 100.90
& 96.75 & 6.58$\times$ \\

\midrule

\multirow{4}{*}{\rotatebox[origin=c]{90}{PRO 6000}}
& Kimi-VL-A3B$^{\dagger}$
& 20.00 & 18.90 & Auto
& 95.22 & 107.31 & 93.99 & 95.07 & 100.29
& 98.38 & 5.23$\times$ \\

& InternVL3.5-20B-A4B$^{\dagger}$
& 5.00 & 5.00 & FP8
& 93.67 & 96.64 & 94.40 & 91.70 & 99.49
& 95.18 & 4.57$\times$ \\

& DeepSeek-VL2$^{\dagger}$
& 15.00 & 28.46 & Auto
& 99.12 & 93.24 & 98.62 & 97.75 & 99.27
& 97.60 & 6.45$\times$ \\

& Qwen3-VL-30B-A3B$^{\dagger}$
& 5.00 & 24.31 & FP8
& 95.20 & 97.81 & 94.94 & 98.49 & 100.40
& 97.37 & 6.33$\times$ \\

\bottomrule
\end{tabular}
\end{table*}

\subsection{Experimental Setup}
\label{sec:experimental_setup}
\noindent\textbf{Models and Hardware.}
We evaluate Agent4FastVLM across seven VLM families: LLaVA-1.5~\citep{liu2024improved}, Qwen3-VL~\citep{bai2025qwen3}, DeepSeek-VL2~\citep{wu2024deepseek}, InternVL3.5~\citep{wang2025internvl}, Kimi-VL~\citep{team2025kimi}, Llama-3.2-Vision~\citep{meta2024llama32vision}, and GLM-4.6V~\citep{hong2025glm}. These models span diverse parameter scales, dense and Mixture-of-Experts (MoE) decoders, and heterogeneous visual processing and multimodal integration architectures. We evaluate 13 model--GPU configurations across three NVIDIA GPU architectures: Ampere (A800-SXM4-80GB), Ada Lovelace (RTX 4090 48G), and Blackwell (RTX PRO 6000). E2E speedups are measured against the corresponding Transformers Dense model on the same physical GPU.

\noindent\textbf{Benchmarks and Quality Evaluation.}
We evaluate quality preservation across five benchmarks comprising 23,349 samples: ChartQA~\citep{masry2022chartqa} for chart understanding and reasoning, MMStar~\citep{chen2024we} for vision-dependent multimodal reasoning, TextVQA~\citep{singh2019towards} for scene-text understanding, DocVQA~\citep{mathew2021docvqa} for document comprehension, and POPE~\citep{li2023evaluating} for object hallucination. Following Eq.~\ref{eq:ret}, quality retention is computed as the equally weighted mean of five task-wise score ratios relative to the corresponding Dense baseline, with a threshold of $\tau=0.95$. To reduce search costs, we use 128 samples spanning all five benchmarks for preliminary screening. Final acceptance requires $R(c)\geq0.95$ on the full five-task suite for both the composed model and its final serving configuration.

\noindent\textbf{Inference Benchmarking.}
We use GPU-ready batch-1 end-to-end (E2E) latency as our primary efficiency metric. Agent4FastVLM and the original Dense baseline are evaluated on the same GPU with matched inputs and generation settings. Timing covers visual encoding, token selection, prefill, and decoding from GPU-resident inputs to completion. Each backend undergoes 128 warmup requests and three rounds of 128 measurements. We report mean latency and E2E speedup under natural, fixed-64, and fixed-128 generation. We evaluate static-batch scaling ($B=1,2,4$), summarizing the results in Sec.~\ref{subsec:51_e2e_results} and providing detailed figures and tables in the supplementary material.

\noindent\textbf{Implementation Settings.}
Agent4FastVLM uses GPT-5.6-sol and GPT-6.1-sol for skill adaptation and optimization coordination. We compare with an independent GPT-6 Astra (xhigh) agent and standalone or naively combined baselines under matched quality and E2E evaluation protocols.

\subsection{Main Results}
\label{sec:results}

\subsubsection{End-to-End Inference Performance}
\label{subsec:51_e2e_results}
\noindent\textbf{Batch-1 Performance.}
We compare the final co-optimized configurations against their original Dense baselines under the GPU-ready batch-1 E2E benchmarking protocol. As shown in Tab.~\ref{tab:main_results}, Agent4FastVLM achieves 2.38$\times$--7.82$\times$ E2E speedups across 13 model--GPU configurations spanning seven VLM families and three GPU architectures, with all configurations satisfying the 95\% mean quality-retention constraint across five benchmarks. Mean quality retention ranges from 95.18\% to 101.35\%. Several task-wise retention ratios exceed 100\%, indicating that the optimized models outperform their Dense baselines on those benchmarks.

The evaluated MoE models generally achieve higher E2E speedups than dense models, but optimization headroom also depends on model architecture. InternVL3.5 already incorporates visual-token compression and efficient attention mechanisms~\citep{wang2025internvl}, so Agent4FastVLM applies only 5\% additional visual-token reduction and FFN pruning on both A800 and PRO 6000. Despite identical compression ratios, CDR selects Auto KV on A800 and FP8 E4M3 on PRO 6000, a pattern also observed for Qwen3-VL-30B-A3B. These results underscore that quality-feasible compression alone does not determine the final deployment configuration; attention-backend compatibility and hardware-specific performance must also guide E2E optimization.

\noindent\textbf{Static-Batch Scaling.}
We further evaluate static batch sizes of $B\in\{1,2,4\}$ across 13 model--GPU configurations. Under fixed-128 generation, the Dense Kimi-VL baseline on A800 encounters OOM at $B=4$, leaving 12 complete comparisons. All 12 configurations maintain E2E speedups at $B=4$, with nine achieving higher speedups than at $B=1$. Scaling behavior varies across configurations: DeepSeek-VL2 on A800 improves from 10.93$\times$ to 12.77$\times$, whereas Qwen3-VL-30B-A3B declines from 6.71$\times$ to 6.00$\times$ on A800 and from 6.87$\times$ to 6.08$\times$ on RTX PRO 6000. Full results are provided in the supplementary material.

\subsubsection{Comparison with an Independent Agent}
\label{sec:agent_comparison}
To assess the effectiveness of skill-centric co-optimization, we compare Agent4FastVLM with an independently implemented agent powered by GPT-6 Astra (xhigh). Both target E2E acceleration under the 95\% mean quality-retention constraint. The independent agent designs and implements optimizations without access to Agent4FastVLM's specialized skills, source code, or prior search results. We evaluate three model--GPU configurations: Qwen3-VL-30B-A3B on A800, DeepSeek-VL2-Small on RTX 4090, and InternVL3.5-20B-A4B on RTX PRO 6000.

\begin{table}[t]
\centering
\caption{Comparison of Agent4FastVLM with GPT-6 Astra xhigh.}
\label{tab:agent_comparison}
\small
\setlength{\tabcolsep}{3pt}
\renewcommand{\arraystretch}{1}
\begin{tabular*}{\columnwidth}{
@{\hspace{5pt}\extracolsep{\fill}}lrrrr@{\hspace{5pt}}
}
\toprule
\multirow{2}{*}{Method}
& \multirow{2}{*}{Ret. (\%)}
& \multicolumn{3}{c}{E2E Speedup ($\times$)} \\
\cmidrule(lr){3-5}
& & Natural & Fixed-64 & Fixed-128 \\
\midrule

\multicolumn{5}{@{\hspace{5pt}}l}{
\textbf{Qwen3-VL-30B-A3B}
} \\
GPT-6 Astra
& 99.92 & 1.14 & 1.11 & 1.10 \\
\textbf{Agent4FastVLM}
& 96.75 & \textbf{6.58} & \textbf{6.50} & \textbf{7.18} \\

\midrule
\multicolumn{5}{@{\hspace{5pt}}l}{
\textbf{DeepSeek-VL2-Small}
} \\
GPT-6 Astra
& 99.90 & 1.26 & 1.39 & 1.35 \\
\textbf{Agent4FastVLM}
& 101.35 & \textbf{4.11} & \textbf{4.79} & \textbf{5.10} \\

\midrule
\multicolumn{5}{@{\hspace{5pt}}l}{
\textbf{InternVL3.5-20B-A4B}
} \\
GPT-6 Astra
& 100.00 & 1.32 & 1.45 & 1.41 \\
\textbf{Agent4FastVLM}
& 95.18 & \textbf{4.57} & \textbf{4.61} & \textbf{4.74} \\

\bottomrule
\end{tabular*}
\end{table}

As shown in Tab.~\ref{tab:agent_comparison}, both agents satisfy the 95\% quality-retention constraint across all three configurations. Agent4FastVLM achieves 4.11$\times$--6.58$\times$ E2E speedups under natural generation, compared with 1.14$\times$--1.32$\times$ for the independent agent. This advantage persists under fixed-length generation. The independent agent primarily pursues a single optimization direction, focusing on MoE execution optimization, and tends to stop once it finds a quality-feasible solution rather than exploring complementary acceleration techniques. In contrast, Agent4FastVLM coordinates complementary compression skills, composition-level quality recovery, and hardware-specific deployment refinement. These results highlight the benefits of coordinated optimization over pursuing a single optimization direction.

\subsubsection{Standalone and Naive Composition}
\label{subsec:existing_baselines}
To assess whether standalone and naively combined optimizations achieve comparable E2E acceleration, we evaluate visual-token pruning (FastV~\citep{chen2024image}), structured pruning (LLM-Pruner~\citep{ma2023llm}), weight quantization (GPTQ~\citep{frantar2023gptq}), and runtime optimization (vLLM~\citep{kwon2023efficient}) on LLaVA-1.5-7B (RTX PRO 6000). For standalone and two-method baselines, we select the lowest-latency configurations under natural generation from predefined candidate sets, subject to 95\% mean quality retention. The GPTQ/vLLM variants reuse selected settings without joint retuning, while Agent4FastVLM retains its frozen configuration. All methods are evaluated against the same Dense baseline under matched batch-1 E2E protocols for natural and fixed-length generation.

\begin{table*}[t]
\centering
\noindent\makebox[\textwidth][c]{%
\begin{minipage}[t]{0.475\textwidth}
\vspace{0pt}
\centering

\caption{Naive optimization baselines on LLaVA-1.5-7B.}
\label{tab:existing_baselines}

\scriptsize
\setlength{\tabcolsep}{1.2pt}
\renewcommand{\arraystretch}{1.26}

\begin{tabular*}{\linewidth}{@{\extracolsep{\fill}}lrrrrr@{}}
\toprule
\multirow{2}{*}{Method}
 & \multirow{2}{*}{\shortstack{Ret.\\(\%)}}
 & \multirow{2}{*}{\shortstack{Pref.\\(ms)}}
 & \multicolumn{3}{c}{E2E Speedup ($\times$)} \\
\cmidrule(lr){4-6}
 & & & Nat. & F-64 & F-128 \\
\midrule

Dense   & 100.00 & 33.003 & 1.000 & 1.000 & 1.000 \\
FastV   & 98.90  & 29.352 & 0.866 & 0.860 & 0.846 \\
Pruner  & 97.63  & 35.359 & 0.987 & 0.828 & 0.819 \\
P+F     & 97.49  & 30.147 & 0.968 & 0.770 & 0.798 \\
P+Q+V   & 96.27  & 27.115 & 1.085 & 0.901 & 0.912 \\
P+F+Q+V & 96.62  & 22.556 & 1.063 & 0.882 & 0.866 \\
\midrule

\textbf{Agent4FastVLM} & 95.58 & 22.579
 & \textbf{3.030} & \textbf{3.221} & \textbf{3.335} \\
\bottomrule
\end{tabular*}

\par
{\scriptsize\raggedright
\emph{Note.} P/F/Q/V: LLM-Pruner/FastV/GPTQ/vLLM.
Prefill is a separate decoder CUDA-event interval;
Agent pre-decoder selection is excluded.\par}

\end{minipage}%
\hspace{0.02\textwidth}%
\begin{minipage}[t]{0.505\textwidth}
\vspace{0pt}
\centering

\vspace{-4pt}
\includegraphics[
    width=0.97\linewidth
]{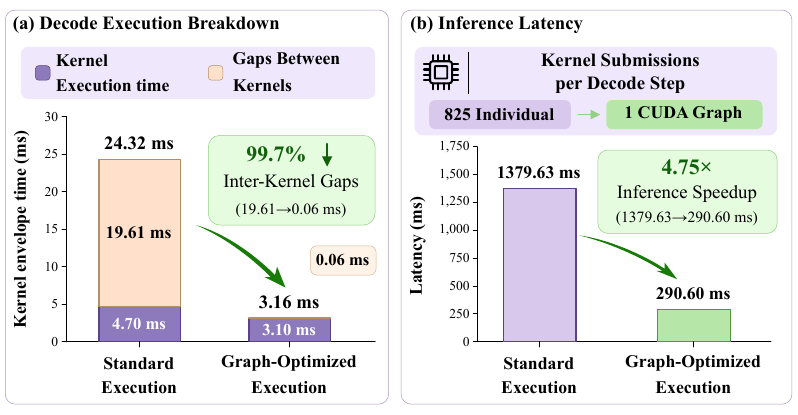}

\par\vspace{6pt}
\setlength{\abovecaptionskip}{0pt}
\captionof{figure}{CUDA Graph analysis on DeepSeek-VL2-Small: (a) decode execution and (b) inference latency.}
\label{fig:runtime_diagnosis}

\end{minipage}%
}%
\end{table*}

As shown in Tab.~\ref{tab:existing_baselines}, standalone optimizations and their direct compositions yield limited E2E acceleration. FastV retains 98.90\% quality but remains slower than Dense across all generation settings. Even the combination of LLM-Pruner, FastV, GPTQ, and vLLM achieves only a 1.06$\times$ speedup under natural generation and remains slower under fixed-length generation. In contrast, Agent4FastVLM achieves 3.03$\times$, 3.22$\times$, and 3.34$\times$ speedups under natural, fixed-64, and fixed-128 generation, respectively. These gains are achieved while maintaining 95.58\% mean quality retention, satisfying the 95\% constraint.

We isolate FastV's effect by comparing quantized LLM-Pruner configurations with and without visual-token reduction under identical weights and runtime settings. Despite reducing visual tokens by 25\% and decoder prefill latency by 16.81\%, FastV increases E2E latency by 2.15\% and 5.34\% under fixed-64 and fixed-128 generation, respectively. This suggests that local computational savings can be offset by additional execution overhead, failing to translate into E2E acceleration. More broadly, the performance gap reflects differences in complete deployment configurations, including pruning, quantization coverage, attention backends, and KV-cache settings, highlighting the importance of coordinated compression and runtime optimization.

\subsection{Ablation Study}
\label{sec:analysis}
\subsubsection{Optimization Interactions}
\label{sec:optimization_interactions}
We investigate how structured pruning, quantization, visual-token reduction, and runtime optimization jointly affect inference performance on Qwen3-VL-4B and DeepSeek-VL2-Small (RTX 4090). Tab.~\ref{tab:optimization_interactions} compares cumulative optimization with runtime-only optimization of the original models under fixed-64 generation, reporting model size, mean quality retention, separately profiled prefill and decode latencies, and measured E2E latency.

\begin{table*}[t]
\centering
\caption{Cumulative compression and runtime-only ablation on RTX 4090 under fixed-64 generation.}
\label{tab:optimization_interactions}

\footnotesize
\setlength{\tabcolsep}{3pt}
\renewcommand{\arraystretch}{1.1}

\begin{tabular*}{\textwidth}{
@{}cl@{\extracolsep{\fill}}ccccccc@{}
}
\toprule
Model
& Configuration
& \shortstack{FFN\\Pruned (\%)}
& \shortstack{Token\\Red. (\%)}
& \shortstack{Size\\(GiB)}
& \shortstack{Ret.\\(\%)}
& \shortstack{Prefill\\ms / $\times$}
& \shortstack{Decode\\ms / $\times$}
& \shortstack{E2E\\ms / $\times$} \\
\midrule

\multirow{6}{*}{\rotatebox[origin=c]{90}{\scriptsize Qwen3-VL-4B}}
& Original & 0.00 & 0.00 & 8.27 & 100.00
& 77.01 / 1.00
& 831.43 / 1.00
& 1012.22 / 1.00 \\

& + SP & 19.88 & 0.00 & 7.27 & 98.05
& 70.54 / 1.09
& 819.78 / 1.01
& 942.62 / 1.07 \\

& + Quant. & 19.88 & 0.00 & 3.00 & 96.54
& 58.37 / 1.32
& 714.16 / 1.16
& 763.69 / 1.33 \\

& + Token & 19.88 & 20.00 & 3.00 & 95.28
& 47.13 / 1.63
& 719.03 / 1.16
& 757.54 / 1.34 \\

& \textbf{+ Runtime} & 19.88 & 20.00 & 3.00 & 95.40
& \textbf{44.56 / 1.73}
& \textbf{205.42 / 4.05}
& \textbf{368.94 / 2.74} \\

\cmidrule(lr){2-9}

& Original + Runtime & 0.00 & 0.00 & 8.27 & 99.83
& 61.58 / 1.25
& 553.31 / 1.50
& 727.38 / 1.39 \\

\midrule

\multirow{6}{*}{\rotatebox[origin=c]{90}{\scriptsize DeepSeek-VL2-Small}}
& Original & 0.00 & 0.00 & 30.08 & 100.00
& 156.26 / 1.00
& 1574.94 / 1.00
& 1440.25 / 1.00 \\

& + SP & 24.47 & 0.00 & 23.28 & 98.86
& 149.60 / 1.04
& 1552.01 / 1.01
& 1422.60 / 1.01 \\

& + Quant. & 24.47 & 0.00 & 7.01 & 106.56
& 51.73 / 3.02
& 1467.04 / 1.07
& 1399.21 / 1.03 \\

& + Token & 24.47 & 40.00 & 7.01 & 101.28
& 35.29 / 4.43
& 1448.50 / 1.09
& 1384.41 / 1.04 \\

& \textbf{+ Runtime} & 24.47 & 40.00 & 7.01 & 101.35
& \textbf{34.56 / 4.52}
& \textbf{202.49 / 7.78}
& \textbf{315.38 / 4.57} \\

\cmidrule(lr){2-9}

& Original + Runtime & 0.00 & 0.00 & 30.08 & 100.08
& 65.94 / 2.37
& 388.95 / 4.05
& 529.03 / 2.72 \\

\bottomrule
\end{tabular*}
\end{table*}

As shown in Tab.~\ref{tab:optimization_interactions}, cumulative compression yields 1.63$\times$ and 4.43$\times$ prefill speedups on Qwen3-VL-4B and DeepSeek-VL2-Small, respectively, but only 1.34$\times$ and 1.04$\times$ E2E speedups before runtime refinement. With compressed weights and the serving backend fixed, visual-token reduction further decreases prefill latency by 19.3\% and 31.8\%, yet improves E2E latency by only 0.8\% and 1.1\%. Runtime refinement raises E2E speedups to 2.74$\times$ and 4.57$\times$, outperforming runtime-only optimization of the original models (1.39$\times$ and 2.72$\times$). Notably, token reduction leaves separately profiled decode latency nearly unchanged, suggesting that prefill savings alone cannot eliminate the costs of autoregressive decoding.

To investigate this remaining execution bottleneck, we compare CUDA Graph replay with graph-disabled execution on compressed DeepSeek-VL2-Small under matched compilation and KV-cache settings. As shown in Fig.~\ref{fig:runtime_diagnosis}(a), CUDA Graph consolidates 825 kernel submissions into a single graph launch per decode step without changing the executed kernel count, reducing inter-kernel gaps from 19.61 to 0.06 ms. The controlled comparison achieves a 4.75$\times$ inference speedup (1379.63 to 290.60 ms), as shown in Fig.~\ref{fig:runtime_diagnosis}(b). These findings demonstrate how repeated execution overhead can limit the realized benefits of compression, motivating hardware-aware deployment refinement.

\subsubsection{Search Efficiency and Quality Recovery}
\label{subsec:search_recovery}

\begin{table*}[t]
\centering
\noindent\makebox[\textwidth][c]{%
\begin{minipage}[t]{0.60\textwidth}
\vspace{0pt}
\centering

\caption{Search efficiency and quality recovery ablations.}
\label{tab:search_ablation}

\setlength{\tabcolsep}{2.8pt}
\renewcommand{\arraystretch}{1.14}
\scriptsize

\resizebox{\linewidth}{!}{%
\begin{tabular}{ccclrrrrrrr}
\toprule
\multirow{2}{*}{Model}
& \multicolumn{3}{c}{Search Mechanisms}
& \multicolumn{4}{c}{Search Workload}
& \multicolumn{3}{c}{Selected Config.} \\
\cmidrule(lr){2-4}
\cmidrule(lr){5-8}
\cmidrule(l){9-11}
& S128 & Early & Recovery
& Comb. & Full & Tasks & GPU (min)
& Ret. (\%) & FFN (\%)
& \shortstack{Token\\Red. (\%)} \\
\midrule

\multirow{6}{*}{\rotatebox[origin=c]{90}{LLaVA-1.5-7B}}
& $\times$ & $\times$ & Paired
& 7 & 7 & 35 & 239.47 & 95.72 & 14.93 & 15 \\

& $\times$ & $\checkmark$ & Paired
& 7 & 2 & 30 & 194.27 & 95.72 & 14.93 & 15 \\

& $\checkmark$ & $\times$ & Paired
& 7 & 5 & 25 & 183.90 & 95.72 & 14.93 & 15 \\

& $\checkmark$ & $\checkmark$ & SP-first
& 14 & 2 & 46 & 294.45 & 95.03 & 4.98 & 20 \\

& $\checkmark$ & $\checkmark$ & Token-first
& 14 & 3 & 39 & 263.98 & 95.08 & 19.91 & 5 \\

& $\checkmark$ & $\checkmark$ & \textbf{Paired}
& \textbf{7} & \textbf{2} & \textbf{22}
& \textbf{154.52} & \textbf{95.72}
& \textbf{14.93} & \textbf{15} \\

\midrule

\multirow{6}{*}{\rotatebox[origin=c]{90}{Qwen3-VL-4B}}
& $\times$ & $\times$ & Paired
& 8 & 8 & 40 & 715.86 & 96.51 & 14.91 & 20 \\

& $\times$ & $\checkmark$ & Paired
& 8 & 2 & 29 & 367.99 & 96.51 & 14.91 & 20 \\

& $\checkmark$ & $\times$ & Paired
& 8 & 7 & 35 & 633.27 & 96.51 & 14.91 & 20 \\

& $\checkmark$ & $\checkmark$ & SP-first
& 15 & 2 & 44 & 491.80 & 95.49 & 4.97 & 30 \\

& $\checkmark$ & $\checkmark$ & Token-first
& 17 & 4 & 56 & 652.52 & 96.60 & 19.88 & 5 \\

& $\checkmark$ & $\checkmark$ & \textbf{Paired}
& \textbf{8} & \textbf{2} & \textbf{23}
& \textbf{346.94} & \textbf{96.51}
& \textbf{14.91} & \textbf{20} \\

\bottomrule
\end{tabular}%
}
\end{minipage}%
\hspace{0.02\textwidth}%
\begin{minipage}[t]{0.38\textwidth}
\vspace{0pt}
\centering

\includegraphics[width=\linewidth]{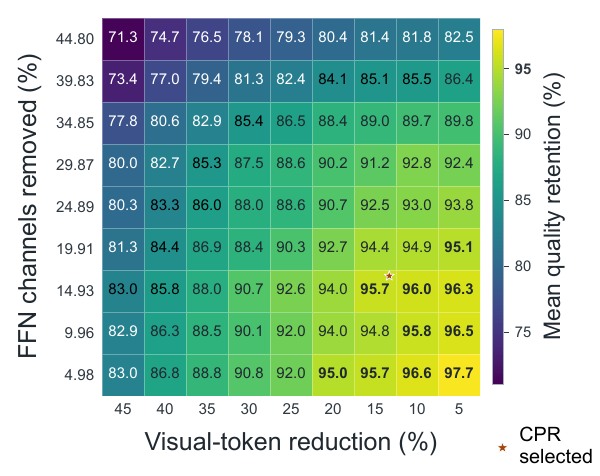}

\par
\setlength{\abovecaptionskip}{5pt}
\captionof{figure}{Quality retention across 81 pruning--token combinations on LLaVA-1.5-7B.}
\label{fig:quality_heatmap}

\end{minipage}%
}%
\end{table*}

Joint optimization of FFN pruning and visual-token retention yields up to $mn$ combinations for $m$ pruning levels and $n$ token-retention levels. Each pruning level requires separate model reconstruction and fresh quantization calibration, while each combination requires quality evaluation. Moreover, independently screened optimizations may violate quality constraints when composed. We therefore examine whether ESS reduces search costs and CPR efficiently recovers quality-feasible configurations.

We compare six ablation variants on each of LLaVA-1.5-7B and Qwen3-VL-4B, examining Search128 screening, task-level early rejection, and recovery strategies (paired, SP-first, and Token-first). We report explored combinations, full-suite and task-level evaluation workloads, replay-estimated search costs, and the quality retention and compression levels of selected configurations. Final acceptance requires $R(c)\geq0.95$ on the complete five-task suite.

Despite passing individual quality screens, the most aggressive compositions retain only 71.30\% and 73.70\% mean quality on LLaVA-1.5-7B and Qwen3-VL-4B, respectively. Guided by composition-level quality feedback, CPR jointly restores FFN capacity and visual tokens, achieving 95.72\% and 96.51\% retention after evaluating just seven and eight combinations, respectively. These results demonstrate the effectiveness of paired recovery in efficiently restoring quality feasibility after composition.

As shown in Tab.~\ref{tab:search_ablation}, ESS reduces search workload without changing the configurations selected by CPR. Search128 screening and task-level early rejection reduce task evaluations from 35 to 22 on LLaVA-1.5-7B and from 40 to 23 on Qwen3-VL-4B. Search costs decrease from 239.47 to 154.52 GPU-minutes (35.5\%) and from 715.86 to 346.94 GPU-minutes (51.5\%), respectively, as estimated by offline replay of execution intervals. Search128 yields greater savings on LLaVA-1.5-7B, whereas early rejection is more effective on Qwen3-VL-4B.

To evaluate the effectiveness of CPR, we compare paired recovery against SP-first and Token-first strategies under the same quality constraint. Within a ten-candidate budget, CPR finds feasible configurations on both LLaVA-1.5-7B and Qwen3-VL-4B after evaluating seven and eight combinations, respectively, whereas neither sequential strategy succeeds. Reaching feasibility requires 14 candidates for both sequential strategies on LLaVA-1.5-7B, and 15 and 17 candidates on Qwen3-VL-4B, respectively. These results demonstrate that jointly restoring FFN capacity and visual tokens enables CPR to satisfy quality constraints with substantially fewer candidate evaluations.

To further examine composition-level quality trade-offs, we exhaustively evaluate all 81 pruning--token-reduction combinations on LLaVA-1.5-7B. As shown in Fig.~\ref{fig:quality_heatmap}, only ten combinations satisfy the 95\% quality constraint, with just three lying on the compression Pareto frontier. CPR identifies one of these non-dominated configurations, achieving 95.72\% retention with 14.93\% FFN pruning and 15\% visual-token reduction after evaluating only seven combinations. Increasing either pruning to 19.91\% or token reduction to 20\% lowers retention to 94.4\% or 94.0\%, respectively. These results reveal a narrow feasibility boundary and demonstrate CPR's ability to identify an effective compression trade-off without exhaustive search.

\subsubsection{Token Selection and Runtime Compatibility}
\label{subsec:token_runtime}
We investigate the compatibility of visual-token pruning strategies with optimized execution on LLaVA-1.5-7B (RTX PRO 6000), using a shared GPTQ model without FFN pruning. FastV correctly performs middle-decoder token reduction under eager execution, but its pruning path is bypassed under the tested vLLM O2 profile despite successful compilation and CUDA Graph capture. In contrast, our proposed pre-decoder visual-token pruning strategy preserves effective token reduction under O2. These results highlight the importance of execution-level compatibility verification when selecting and deploying optimization skills. Detailed compatibility checks and matched runtime comparisons are provided in the supplementary material.

\section{Conclusion}
We introduced \textbf{Agent4FastVLM}, a skill-centric framework for quality-constrained VLM inference co-optimization. ESS screens and composes reusable optimization skills, CPR recovers quality-feasible combinations, and CDR refines deployment using hardware evidence. Across seven VLM families and three GPU architectures, Agent4FastVLM achieves 2.38$\times$--7.82$\times$ E2E speedups with at least 95\% mean quality retention, demonstrating the importance of coordinating compression and runtime optimization beyond isolated gains. Future research could explore more general agentic co-optimization paradigms that accommodate emerging acceleration techniques and their interactions. Promising directions include transferable optimization knowledge across heterogeneous accelerators and serving backends, as well as workload-adaptive optimization of latency, throughput, and memory.

\section*{LLM Usage Statement}
We used GPT-5.6-sol and GPT-6.1-sol as agents within Agent4FastVLM to inspect model interfaces, implement and adapt optimization skills, diagnose execution failures, and coordinate and execute multi-step compression and deployment experiments. GPT-6 Astra (xhigh) served as the independent general-purpose agent baseline. ChatGPT's web interface was used for language polishing, editorial refinement, and figure-layout assistance. The authors established the research objectives and experimental design, supervised the agent-assisted work, reviewed the experimental results and scientific claims, and take full responsibility for the methodology, implementation, experiments, and manuscript.

{
    \small
    \bibliographystyle{ieeenat_fullname}
    \bibliography{main}
}

\clearpage
\setcounter{page}{1}
\maketitlesupplementary
\section{Experimental Details}
\label{sec:supp_settings}

\subsection{Quality Evaluation}
\label{subsec:quality_eval}
\noindent\textbf{Full-Suite Evaluation.}
We evaluate all five benchmarks using the task-specific protocols of LMMs-Eval~\cite{zhang2025lmms}, with sample counts and evaluation metrics summarized in Tab.~\ref{tab:supp_quality_tasks}. For each VLM, Dense and optimized configurations are evaluated on identical samples with consistent native preprocessing, prompting, generation settings, and answer extraction. Final quality feasibility is determined by the complete five-task evaluation rather than preliminary screening.

\begin{table}[htbp]
    \centering
    \caption{Evaluation benchmarks and metrics.}
    \label{tab:supp_quality_tasks}
    \resizebox{\columnwidth}{!}{%
        \begin{tabular}{lrl}
            \toprule
            Benchmark & Samples & Metric \\
            \midrule
            ChartQA & 2,500 & Relaxed accuracy \\
            MMStar & 1,500 & Average accuracy \\
            TextVQA (val.) & 5,000 & Exact match \\
            DocVQA (val.) & 5,349 & ANLS \\
            POPE & 9,000 & F1 score \\
            \bottomrule
        \end{tabular}%
    }
\end{table}

\noindent\textbf{Preliminary Screening.}
To reduce search costs, we use Search128 and Dev256 for lightweight quality screening before full-suite evaluation. Search128 contains 128 image--question pairs across eight task categories (Tab.~\ref{tab:supp_screen_dist}), while Dev256 includes these samples and 128 additional samples with the same category distribution. Local retention is computed as the ratio of candidate to Dense macro scores, equally averaged across categories using deterministic answer matching. For independent token selection and structured pruning, candidates with at least 97.5\% Search128 retention pass directly; otherwise, 95\% Dev256 retention is required. Quantization always requires Dev256 confirmation. These screening results do not replace full-suite quality validation.
\begin{table}[htbp]
    \centering
    \caption{Category distribution of the lightweight screening sets.}
    \label{tab:supp_screen_dist}
    \small
    \setlength{\tabcolsep}{5pt}
    \begin{tabular}{@{}lrr@{}}
        \toprule
        Category & Search128 & Dev256 \\
        \midrule
        General VQA / Reasoning & 20 & 40 \\
        Scene / Action / Relations & 12 & 24 \\
        Chart / Table / Numerical & 18 & 36 \\
        Instruction / Structured Text & 10 & 20 \\
        OCR / Document / Small Text & 24 & 48 \\
        Object / Attributes & 14 & 28 \\
        Spatial / Counting / Localization & 18 & 36 \\
        Grounding / Hallucination & 12 & 24 \\
        \midrule
        Total & 128 & 256 \\
        \bottomrule
    \end{tabular}
\end{table}

\subsection{Optimization Settings}
\label{subsec:optimization_settings}
\noindent\textbf{Structured Pruning.} We collect model-specific activation statistics from visual prefill, text prefill, and decoding, weighting the three stages equally. FFN channel importance is estimated in FP32 from post-gated activation statistics and down-projection weight norms. Most models use 128-channel pruning groups, while DeepSeek-VL2-Small and InternVL3.5 GPT-OSS use 64-channel groups to accommodate their FFN dimensions. Hardware profiling measures group-aligned FFN widths on the target GPU, with a minimum width ratio of 25\%, five warmup iterations, and 20 measurement iterations. Progressive pruning follows the normalized marginal importance cost, targeting approximately 5\% additional FFN parameter removal per step, with at most 20 quality candidates in the reference configurations. Candidates failing the Dev quality threshold trigger a one-level rollback. Selected pruning recipes are applied by physically slicing FFN projections, followed by shape verification before downstream optimization.

\noindent\textbf{Visual Token Selection.} We rank post-encoder visual features by FP32 $\ell_2$-norm scores while enforcing spatial coverage. We use $6\times6$ coverage grids for Qwen3-VL, LLaVA-1.5, InternVL3.5, GLM-4.6V, and Llama-3.2-Vision, and $4\times4$ grids for DeepSeek-VL2 and Kimi-VL. Independent token search progressively reduces the retention ratio from 0.95 to 0.10 in steps of 0.05, stopping after two consecutive Dev-stage failures. For multi-tile inputs, selection operates independently within each tile while preserving required layout tokens and spatial ordering. Model-specific adaptations maintain positional and attention-mask consistency, including aligned DeepStack features in Qwen3-VL and compacted cross-attention visual memory in Llama-3.2-Vision. Actual token counts and sequence alignment are verified without modifying native image preprocessing or resolution.

\noindent\textbf{Quantization and Calibration.}
We employ GPTQModel-based W4A16 quantization, with the agent adapting candidate configurations to model-specific constraints and selecting qualified routes based on quality and latency evidence. Calibration uses 128 image--question inputs per configuration, excluding Search128 samples to avoid overlap with preliminary quality screening. Quantization coverage is adapted to architectural compatibility, with sensitive components retained in higher precision. Following structured pruning, the agent coordinates fresh calibration and quantization, followed by precision and runtime compatibility validation.

\noindent\textbf{Final Deployment Configurations.}
Tab.~\ref{tab:supp_deployment_configs} summarizes the quantization and runtime configurations selected by Agent4FastVLM across all 13 model--GPU settings. Rather than applying a fixed optimization configuration, Agent4FastVLM adaptively selects quantization granularity, attention backends, encoder compilation settings, and KV-cache precision according to model characteristics and target hardware.
\begin{table*}[t]
\centering
\caption{\textbf{Final deployment configurations of Agent4FastVLM.} All configurations use GPTQ W4A16 quantization and decoder CUDA Graphs. Group denotes the quantization group size, and FP8 refers to E4M3 KV-cache precision.}
\label{tab:supp_deployment_configs}
\footnotesize
\setlength{\tabcolsep}{4pt}
\renewcommand{\arraystretch}{1.2}
\begin{tabular*}{\textwidth}{@{\extracolsep{\fill}}clcccccc}
\toprule
Hardware & Model & Group & Attn. Backend & Opt. Level
& Vision Compile & KV & Max Context \\
\midrule
\multirow{5}{*}{\rotatebox[origin=c]{90}{\textit{RTX 4090}}}
& Qwen3-VL-4B          & 128 & FlashAttention   & O1 & $\times$   & Auto & 32768 \\
& LLaVA-1.5-7B         & 128 & FlashInfer        & O2 & $\times$   & FP8  & 4096 \\
& GLM-4.6V-Flash       & 128 & FlashAttention   & O1 & $\times$   & Auto & 32768 \\
& Llama-3.2-11B-Vision & 128 & FlashAttention   & O2 & $\times$   & Auto & 8192 \\
& DeepSeek-VL2-Small   & 64  & Triton MLA       & O2 & $\times$   & Auto & 4096 \\
\midrule
\multirow{4}{*}{\rotatebox[origin=c]{90}{\textit{A800}}}
& Kimi-VL-A3B          & 128 & Triton MLA       & O2 & \checkmark & Auto & 131072 \\
& InternVL3.5-20B-A4B  & 32  & Triton Attention & O2 & \checkmark & Auto & 8192 \\
& DeepSeek-VL2         & 128 & Triton MLA       & O2 & $\times$   & Auto & 4096 \\
& Qwen3-VL-30B-A3B     & 128 & FlashAttention   & O2 & $\times$   & Auto & 32768 \\
\midrule
\multirow{4}{*}{\rotatebox[origin=c]{90}{\textit{PRO 6000}}}
& Kimi-VL-A3B          & 128 & Triton MLA       & O2 & \checkmark & Auto & 131072 \\
& InternVL3.5-20B-A4B  & 64  & Triton Attention & O2 & $\times$   & FP8  & 8192 \\
& DeepSeek-VL2         & 128 & Triton MLA       & O2 & $\times$   & Auto & 4096 \\
& Qwen3-VL-30B-A3B     & 128 & FlashInfer        & O2 & $\times$   & FP8  & 32768 \\
\bottomrule
\end{tabular*}
\end{table*}

\subsection{Inference Benchmarking}
\label{sec:supp_timing_protocol}
We measure batch-1 GPU-ready E2E inference latency, starting with native inputs prepared on the GPU before vision encoder execution and ending when generated token IDs are returned and GPU execution completes. The measured interval covers visual encoding, token selection, decoder prefill, autoregressive decoding, and runtime overhead, while excluding CPU preprocessing, initial host-to-device transfer, and detokenization. Each optimized configuration is compared against its original Dense baseline on the same physical GPU, using identical inputs and generation settings. For each backend and generation mode, we perform 128 warmup requests followed by three measurement rounds of 128 requests each. We evaluate natural generation and fixed-length generation of exactly 64 or 128 new tokens, with early stopping disabled for the latter. E2E speedups are computed from the aggregate inference times of matched Dense and optimized runs. The separate static-batch protocol is detailed in Sec.~\ref{subsec:supp_batch_protocol}.

\section{Cross-Benchmark Quality Evaluation}
\label{sec:cross_benchmark}

\noindent\textbf{Evaluation Protocol.}
To assess the ability of Agent4FastVLM to discover optimization configurations that generalize beyond the original benchmark suite, we report results on five external benchmarks evaluated across all 13 model--GPU configurations, comprising 17,217 samples: RealWorldQA~\citep{xai2024realworldqa}, OCRBench~\citep{liu2024ocrbench}, MME~\citep{fu2025mme}, GQA~\citep{hudson2019gqa}, and VQAv2 Lite~\citep{goyal2017making}. We directly reuse the model artifacts and deployment settings selected by Agent4FastVLM without further search, recalibration, or runtime tuning. Dense and optimized configurations are evaluated using LMMs-Eval with matched inputs, prompts, zero-shot greedy generation, and task-specific scoring protocols. Following Eq.~\ref{eq:ret}, mean quality retention is computed as the equally weighted average of task-wise score ratios relative to the corresponding Dense baseline.

\noindent\textbf{Results and Analysis.}
As shown in Tab.~\ref{tab:cross_benchmark}, the final configurations discovered by Agent4FastVLM achieve an overall mean quality retention of 96.28\% on the five external benchmarks, closely matching the 97.04\% retention on the original suite. Eight of the 13 configurations maintain at least 95\% mean retention, with a median of 95.98\%. Notably, average retention exceeds 97\% on RealWorldQA, GQA, and VQAv2 Lite, with 12 of the 13 configurations retaining at least 95\% quality on GQA. Although some configurations exhibit greater quality degradation on OCRBench and MME, overall retention remains high without further optimization. These results indicate that Agent4FastVLM discovers co-optimized configurations that preserve diverse visual-language capabilities beyond the benchmarks used to guide optimization.

Agent4FastVLM also exhibits consistent cross-benchmark quality preservation across heterogeneous hardware platforms. For the four models evaluated on both A800 and RTX PRO 6000, external mean retention differs by less than 1.5 percentage points despite hardware-specific optimization configurations. This consistency highlights the ability of Agent4FastVLM to adapt its optimization decisions to different deployment environments while maintaining comparable cross-benchmark quality.

Furthermore, Agent4FastVLM can preserve cross-benchmark quality even under substantial compression. On A800, DeepSeek-VL2 achieves 96.79\% mean retention and exceeds 95\% retention on every external benchmark despite 42.66\% FFN pruning, 20\% visual-token reduction, and W4A16 quantization. The same configuration achieves a $7.82\times$ E2E speedup under the original benchmarking protocol. In our evaluation, the larger variants of both Qwen3-VL and DeepSeek-VL2 achieve higher external mean retention than their smaller counterparts, suggesting greater potential optimization headroom in larger models. These observations highlight the ability of Agent4FastVLM to exploit model-specific optimization opportunities while preserving diverse visual-language capabilities.

\begin{table*}[t]
\centering
\caption{\textbf{Cross-benchmark quality retention (\%) of Agent4FastVLM.} Original and External denote mean retention on the original and external five-task suites, respectively. Bold external means indicate retention of at least 95\%. Overall Mean averages over all 13 model--GPU configurations.}
\label{tab:cross_benchmark}
\small
\setlength{\tabcolsep}{4pt}
\renewcommand{\arraystretch}{1.10}
\begin{tabular*}{\textwidth}{@{\extracolsep{\fill}}clrrrrrrr@{}}
\toprule
& & \multicolumn{5}{c}{External Benchmarks} & \multicolumn{2}{c}{Mean Retention} \\
\cmidrule(lr){3-7}
\cmidrule(l){8-9}
Hardware & Model & RealWorldQA & OCRBench & MME & GQA & VQAv2 Lite & Original & External \\
\midrule
\multirow{5}{*}{\rotatebox[origin=c]{90}{RTX 4090}}
& Qwen3-VL-4B         & 97.45 & 93.49 & 80.21 & 95.33  & 94.06  & 95.40  & 92.11 \\
& LLaVA-1.5-7B        & 94.63 & 90.10 & 94.22 & 96.60  & 95.99  & 95.58  & 94.31 \\
& GLM-4.6V-Flash      & 98.16 & 97.50 & 93.41 & 96.82  & 94.03  & 97.92  & \textbf{95.98} \\
& Llama-3.2-11B-Vision & 94.23 & 94.86 & 85.33 & 142.06 & 119.49 & 99.20  & \textbf{107.19} \\
& DeepSeek-VL2-Small  & 97.15 & 91.89 & 93.19 & 97.77  & 97.21  & 101.35 & \textbf{95.44} \\
\midrule
\multirow{4}{*}{\rotatebox[origin=c]{90}{A800}}
& Kimi-VL-A3B         & 101.60 & 83.86 & 97.40 & 95.66 & 95.29  & 95.89 & 94.76 \\
& InternVL3.5-20B-A4B & 97.96  & 96.45 & 95.56 & 99.36 & 100.44 & 95.71 & \textbf{97.96} \\
& DeepSeek-VL2        & 96.95  & 96.82 & 95.69 & 98.10 & 96.40  & 95.22 & \textbf{96.79} \\
& Qwen3-VL-30B-A3B    & 96.55  & 92.41 & 90.61 & 94.99 & 92.10  & 96.75 & 93.33 \\
\midrule
\multirow{4}{*}{\rotatebox[origin=c]{90}{PRO 6000}}
& Kimi-VL-A3B         & 101.39 & 88.52 & 98.22 & 95.93  & 97.09 & 98.38 & \textbf{96.23} \\
& InternVL3.5-20B-A4B & 96.13  & 93.49 & 96.14 & 98.34  & 98.53 & 95.18 & \textbf{96.53} \\
& DeepSeek-VL2        & 97.67  & 98.53 & 95.39 & 100.72 & 98.73 & 97.60 & \textbf{98.21} \\
& Qwen3-VL-30B-A3B    & 94.53  & 91.10 & 93.04 & 95.23  & 90.28 & 97.37 & 92.84 \\
\midrule
\multicolumn{2}{l}{Overall Mean}
& 97.26 & 93.00 & 92.95 & 100.53 & 97.66 & 97.04 & \textbf{96.28} \\
\bottomrule
\end{tabular*}
\end{table*}

\section{Co-Optimization Challenges}
\label{sec:supp_cooptimization}
Combining multiple acceleration techniques involves more than searching their configuration parameters. In heterogeneous VLMs, individual optimizations can change the structural, numerical, and execution conditions required by subsequent techniques. We analyze these dependencies and explain how they motivate the skill-centric design of Agent4FastVLM.

\noindent\textbf{Dependencies between Compression Techniques.}
Structured pruning and quantization interact through changes in tensor structures, channel importance, and activation distributions. Structural modifications may invalidate previously collected calibration statistics, while quantization introduces numerical perturbations and constraints on weight representations. Consequently, independently optimized model artifacts cannot always be directly combined without reconstruction or recalibration. Agent4FastVLM manages these dependencies through coordinated candidate construction, fresh quantization calibration after structured pruning, and verified artifact reuse across compatible configurations.

\noindent\textbf{Composition-Level Quality.}
Structured pruning reduces model capacity, quantization introduces numerical perturbations, and visual-token reduction removes input information. Their effects propagate through the same model and need not be independent. Consequently, configurations that pass individual quality screening may violate the quality constraint after composition, as observed in Tab.~\ref{tab:search_ablation}. Agent4FastVLM addresses this interaction through CPR, jointly restoring FFN capacity and visual tokens based on composition-level quality feedback.

\noindent\textbf{Runtime Compatibility.}
Compression techniques introduce execution requirements that may conflict with optimized serving backends. Attention-based visual-token pruning may require intermediate attention scores and dynamic sequence compaction, complicating its integration with fused attention and compiled execution. Similarly, physically pruned FFNs must satisfy the geometric constraints of downstream quantization and serving kernels. As shown in Tab.~\ref{tab:supp_hardware_width}, width configurations that support native execution may not satisfy
the packed-weight requirements of optimized deployment. As demonstrated in Tab.~\ref{tab:supp_token_runtime}, successful compilation and inference do not necessarily guarantee that the intended optimization remains effective. Agent4FastVLM incorporates execution verification and model-specific skill adaptation to address such compatibility issues.

\noindent\textbf{End-to-End Efficiency.}
The realized latency benefit of an optimization depends on its interaction with other compression and runtime techniques. Reducing computation or parameter storage may shift inference bottlenecks, while additional selection, indexing, and kernel submission overhead can offset computational savings. As shown in Tab.~\ref{tab:existing_baselines}, enabling FastV in a quality-feasible full-stack configuration reduces decoder prefill latency but increases overall E2E latency. Agent4FastVLM therefore uses measured deployment performance to guide runtime and KV-cache refinement through CDR.

\noindent\textbf{Role of Agentic Coordination.}
Conventional configuration search assumes predefined optimization implementations, candidate spaces, and evaluation procedures. Across heterogeneous VLMs, however, these prerequisites require model-specific adaptation, dependency-aware construction, execution repair, and mechanism verification. Agent4FastVLM integrates these responsibilities into a skill-centric workflow, where ESS constructs and screens optimization candidates, CPR navigates coupled compression dimensions through quality feedback, and CDR refines deployment using hardware evidence. Validated skill adaptations and execution knowledge are accumulated across optimization tasks, enabling subsequent searches to build upon reusable capabilities.

\section{Skill Adaptation and Accumulation}
\label{sec:supp_adaptation}
\begin{table*}[t]
    \centering
    \caption{Evolution and reuse of MoE optimization skills across VLM architectures and deployment settings.}
    \label{tab:supp_skill_evolution}
    \small
    \setlength{\tabcolsep}{4pt}
    \renewcommand{\arraystretch}{1.2}
    \begin{tabularx}{\textwidth}{@{}
        >{\raggedright\arraybackslash}p{0.14\textwidth}
        >{\raggedright\arraybackslash}p{0.23\textwidth}
        >{\raggedright\arraybackslash}X
        >{\raggedright\arraybackslash}p{0.21\textwidth}
        @{}}
        \toprule
        Stage & Model / Challenge & Skill Adaptation or Reuse & Validation Evidence \\
        \midrule

        \textbf{Existing Skill}
        &
        Qwen3-VL-MoE with packed expert FFNs.
        &
        Established reusable expert-pruning and allocation mechanisms.
        &
        Qualified pruning recipes and physical artifact verification.
        \\

        \midrule

        \textbf{Architecture Adaptation}
        &
        InternVL3.5 GPT-OSS on RTX PRO 6000 with incompatible expert layouts.
        &
        Adapt existing MoE pruning to interleaved projections and biases while preserving native routing.
        &
        Verified expert topology, physical tensor shapes, and clean reload.
        \\

        \midrule

        \textbf{Execution Repair}
        &
        Missing calibration observations for some pruned GPT-OSS experts.
        &
        Extend GPTQ calibration with selective expert replay using the pruned model's hidden states.
        &
        Passed GPTQ solver checks, precision audits, and clean reload.
        \\

        \midrule

        \textbf{Subsequent Reuse}
        &
        InternVL3.5 GPT-OSS on A800 with different deployment interfaces.
        &
        Reuse validated GPT-OSS pruning and quantization utilities while adapting model loading and serving integration.
        &
        Revalidated optimization artifacts, native quality, and serving execution.
        \\

        \bottomrule
    \end{tabularx}
\end{table*}
\noindent\textbf{Skill Adaptation.}
For a new VLM, Agent4FastVLM examines existing optimization skills to identify reusable mechanisms and architecture-specific constraints. Rather than implementing each method from scratch, it extends validated skills through targeted modifications to model interfaces and tensor operations. Tab.~\ref{tab:supp_skill_evolution} illustrates this process through the adaptation, repair, and subsequent reuse of MoE optimization skills. Similarly, visual token selection is extended to Llama-3.2-Vision by reusing the shared feature-selection mechanism while adapting memory compaction, attention masks, and cache handling to its cross-attention architecture.

\noindent\textbf{Execution Repair.}
Execution feedback further guides skill refinement. In InternVL3.5 GPT-OSS, GPTQ export failed when some experts received no calibration observations after structured pruning. The quantization skill was extended with selective expert replay to recover the missing statistics without changing native routing. The repaired implementation passed GPTQ solver checks, precision audits, and clean reloads. Such execution failures trigger targeted repair and revalidation rather than being treated as quality-based candidate rejection.

\noindent\textbf{Skill Accumulation.}
Validated adaptations and repairs are retained as reusable skill implementations, together with their compatibility checks and execution evidence. As demonstrated in Tab.~\ref{tab:supp_skill_evolution}, the extended GPT-OSS pruning and quantization mechanisms were subsequently reused on A800, with additional adaptations to model-loading and serving interfaces. This accumulation enables the agent to build on previously validated capabilities while requiring model-specific pruning recipes, calibration statistics, and hardware measurements to be established for each new deployment.

\section{Skill Design Analysis}
\label{sec:supp_skill_design}
We examine three design choices underlying the reusable compression skills in Agent4FastVLM: spatially constrained visual-token selection, importance-aware FFN allocation, and hardware-aware FFN width selection. These studies investigate quality preservation, computational efficiency, and deployment compatibility.

\subsection{Spatial Coverage in Token Selection}
\label{sec:supp_spatial_coverage}


A straightforward approach to visual-token reduction is to retain tokens with the highest feature magnitudes.  However, global magnitude ranking may concentrate selected tokens in a few salient regions, overlooking spatially distributed visual information. To address this limitation, Agent4FastVLM incorporates spatial coverage into magnitude-based selection, preserving the highest-scoring token from each spatial region before filling the remaining budget through global ranking. To evaluate this design, we compare our coverage-aware selection against conventional magnitude-based selection on LLaVA-1.5-7B and DeepSeek-VL2-Small using RTX 4090. We use $6\times6$ spatial grids for LLaVA and $4\times4$ grids per image tile for DeepSeek-VL2-Small, evaluating six token-retention budgets with matched token counts and the complete five-task quality suite.

\begin{table*}[t]
\centering
\caption{\textbf{Effect of spatial coverage on magnitude-based visual-token selection.} Native benchmark scores (\%) under matched token budgets. Token Red. denotes the fraction of original visual tokens removed, with protected tokens included in the denominator. $R$ is the mean five-task quality retention relative to Dense, and $\Delta R$ denotes the improvement of Ours over magnitude-only selection in percentage points.}
\label{tab:supp_spatial_coverage}
\footnotesize
\setlength{\tabcolsep}{3pt}
\renewcommand{\arraystretch}{1.2}
\begin{tabular*}{\textwidth}{@{\extracolsep{\fill}}crlrrrrrrr@{\hspace{10pt}}}
\toprule
& & & \multicolumn{5}{c}{Native Task Score (\%)} & & \\
\cmidrule(lr){4-8}
Model & Token Red. (\%) & Method
& ChartQA & MMStar & TextVQA & DocVQA & POPE
& $R$ & $\Delta R$ \\
\midrule

\multirow{12}{*}{\rotatebox[origin=c]{90}{\textit{LLaVA-1.5-7B}}}
& \multirow{2}{*}{93.75}& Magnitude
& 12.00 & 23.27 & 7.24 & 6.82 & 0.00 & 36.37 & -- \\
& & \textbf{Ours}
& 12.00 & 27.89 & 17.83 & 8.54 & 53.02
& 57.59 & \textbf{+21.22} \\

\cmidrule(lr){2-10}
& \multirow{2}{*}{87.50} & Magnitude
& 11.76 & 24.55 & 8.17 & 6.88 & 4.64 & 38.42 & -- \\
& & \textbf{Ours}
& 12.00 & 27.77 & 17.62 & 8.37 & 50.74
& 56.74 & \textbf{+18.32} \\

\cmidrule(lr){2-10}
& \multirow{2}{*}{75.00} & Magnitude
& 12.08 & 25.11 & 16.40 & 8.42 & 44.94 & 53.38 & -- \\
& & \textbf{Ours}
& 12.00 & 27.40 & 21.43 & 9.24 & 59.38
& 60.89 & \textbf{+7.51} \\

\cmidrule(lr){2-10}
& \multirow{2}{*}{66.67} & Magnitude
& 12.04 & 27.95 & 24.53 & 10.00 & 68.86 & 65.45 & -- \\
& & \textbf{Ours}
& 12.12 & 28.86 & 26.41 & 10.59 & 72.09
& 68.13 & \textbf{+2.68} \\

\cmidrule(lr){2-10}
& \multirow{2}{*}{50.00} & Magnitude
& 12.76 & 30.70 & 36.06 & 15.17 & 82.47 & 80.31 & -- \\
& & \textbf{Ours}
& 12.68 & 31.05 & 36.38 & 15.15 & 82.60
& 80.58 & +0.27 \\

\cmidrule(lr){2-10}
& \multirow{2}{*}{14.93} & Magnitude
& 17.12 & 32.43 & 46.49 & 22.88 & 84.99 & 97.68 & -- \\
& & \textbf{Ours}
& 17.12 & 32.43 & 46.49 & 22.88 & 84.99
& 97.68 & 0.00 \\

\midrule

\multirow{12}{*}{\rotatebox[origin=c]{90}{\textit{DeepSeek-VL2-Small}}}
& \multirow{2}{*}{88.69} & Magnitude
& 18.72 & 42.37 & 21.06 & 24.00 & 81.16 & 52.83 & -- \\
& & \textbf{Ours}
& 18.36 & 43.72 & 30.12 & 21.97 & 81.96
& 55.05 & \textbf{+2.22} \\

\cmidrule(lr){2-10}
& \multirow{2}{*}{84.26} & Magnitude
& 23.64 & 44.68 & 27.90 & 34.47 & 85.14 & 61.06 & -- \\
& & \textbf{Ours}
& 23.12 & 45.51 & 33.11 & 32.99 & 85.35
& 62.08 & \textbf{+1.02} \\

\cmidrule(lr){2-10}
& \multirow{2}{*}{72.43} & Magnitude
& 32.36 & 48.69 & 47.08 & 57.69 & 87.65 & 77.47 & -- \\
& & \textbf{Ours}
& 32.44 & 48.33 & 48.84 & 57.40 & 87.74
& 77.77 & +0.30 \\

\cmidrule(lr){2-10}
& \multirow{2}{*}{64.05} & Magnitude
& 36.08 & 51.01 & 60.22 & 66.99 & 87.74 & 85.54 & -- \\
& & \textbf{Ours}
& 35.92 & 51.08 & 60.74 & 67.29 & 87.73
& 85.69 & +0.15 \\

\cmidrule(lr){2-10}
& \multirow{2}{*}{48.29} & Magnitude
& 39.12 & 54.10 & 75.37 & 75.87 & 88.14 & 94.03 & -- \\
& & \textbf{Ours}
& 39.32 & 54.20 & 75.52 & 75.85 & 88.10
& 94.17 & +0.15 \\

\cmidrule(lr){2-10}
& \multirow{2}{*}{14.29} & Magnitude
& 40.52 & 57.66 & 80.43 & 79.83 & 87.61 & 98.00 & -- \\
& & \textbf{Ours}
& 40.52 & 57.66 & 80.43 & 79.83 & 87.61
& 98.00 & 0.00 \\

\bottomrule
\end{tabular*}
\end{table*}

As shown in Tab.~\ref{tab:supp_spatial_coverage}, incorporating spatial coverage into magnitude-based selection substantially improves quality retention under aggressive visual-token reduction. At the highest reduction ratios, our method improves mean retention by 21.22 and 2.22 percentage points on LLaVA-1.5-7B and DeepSeek-VL2-Small, respectively. Notably, on the object-hallucination benchmark POPE, magnitude-only selection yields an F1 score of 0.00\% at 93.75\% token reduction on LLaVA, whereas our method achieves 53.02\%. Even at 87.50\% reduction, our method maintains 50.74\% F1 compared with only 4.64\% for magnitude-only selection. These advantages gradually diminish at lower reduction ratios, where both strategies eventually achieve identical quality retention.

This behavior is consistent with the spatial distribution of retained visual tokens. At 93.75\% reduction on LLaVA, magnitude-only selection covers an average of just 16.23 out of 36 spatial regions, whereas our method preserves all 36 regions under the same token budget. The pronounced POPE degradation suggests that globally selected high-magnitude features may overlook spatially distributed information important for object-hallucination assessment. By enforcing spatial coverage, our method mitigates this limitation without increasing the number of retained tokens. At the lowest reduction ratios, the selected token sets differ on only five LLaVA samples and one DeepSeek-VL2-Small sample, consistent with their identical quality retention.

\subsection{Adaptive FFN Allocation}
\label{sec:supp_ffn_allocation}

A straightforward approach to structured FFN pruning is to uniformly reduce intermediate widths across decoder layers. However, uniform allocation overlooks differences in layer-wise sensitivity to channel removal. To account for such differences, Agent4FastVLM adaptively allocates pruning budgets according to normalized marginal pruning costs, allowing more sensitive layers to retain greater capacity. We evaluate this design against uniform pruning on LLaVA-1.5-7B, a representative VLM with a standard dense decoder, using an RTX 4090 GPU. Both methods share identical channel-importance rankings, calibration data, and pruning granularity, with exactly matched numbers of removed FFN parameters at each budget. We evaluate quality retention across multiple pruning ratios using the complete five-task evaluation suite.

\begin{figure}[htbp]
    \centering
    \includegraphics[width=\columnwidth]{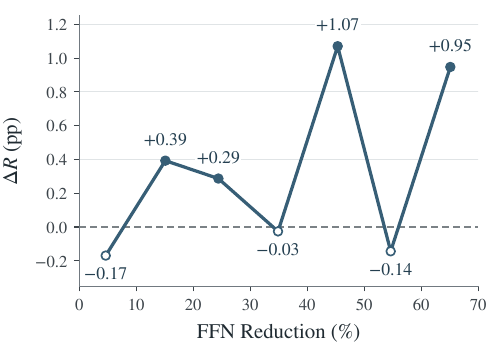}
    \caption{\textbf{Effect of adaptive FFN allocation.}
    $\Delta R$ denotes the difference in mean quality retention between adaptive and uniform allocation under matched FFN parameter reduction budgets on LLaVA-1.5-7B.}
    \label{fig:supp_ffn_allocation}
\end{figure}

As shown in Fig.~\ref{fig:supp_ffn_allocation}, adaptive FFN allocation achieves higher quality retention at four of the seven pruning ratios shown, with gains of up to 1.07 percentage points and marginal degradation of at most 0.17 percentage points at the remaining ratios. Notably, at 24.42\% FFN reduction, adaptive allocation improves quality retention from 94.75\% to 95.04\%, satisfying the quality constraint under the same parameter budget. These results demonstrate the benefits of adaptive FFN allocation at several matched pruning budgets.

\subsection{Hardware-Aware FFN Width Selection}
\label{sec:supp_hardware_width}

While adaptive FFN allocation accounts for layer-wise sensitivity to channel removal, the resulting FFN dimensions also affect operator efficiency and compatibility with downstream optimization techniques. Reducing FFN widths without considering hardware execution characteristics may produce inefficient or incompatible operator shapes.

To investigate this issue, we compare four width-selection strategies on LLaVA-1.5-7B using RTX 4090 GPUs: unrestricted widths (Unconstrained), widths aligned to multiples of 64 or 128 (Aligned-64 and Aligned-128), and widths selected through hardware profiling (Hardware-Probed). All strategies share the same channel-importance scores and adaptive allocation rule, with target FFN reduction ratios of 15\% and 20\%. For Hardware-Probed, we profile 130 candidate widths under representative prefill and decode workloads, retaining widths that improve the measured operator cost over all larger alternatives. We evaluate full-suite quality and batch-1 E2E performance in native BF16 execution, and further examine compatibility with the GPTQ W4A16 and vLLM deployment path.

\begin{table*}[t]
\centering
\caption{\textbf{Effect of FFN width selection on LLaVA-1.5-7B.}
Quality retention and E2E speedups are measured in native BF16 execution.
GPTQ/vLLM indicates compatibility with the tested W4A16
quantization and serving path using group size 128.}
\label{tab:supp_hardware_width}
\footnotesize
\setlength{\tabcolsep}{4pt}
\renewcommand{\arraystretch}{1.1}
\begin{tabular*}{\textwidth}{@{\extracolsep{\fill}}clrrrrrc}
\toprule
& & & & \multicolumn{3}{c}{E2E Speedup ($\times$)} & \\
\cmidrule(lr){5-7}
Target (\%) & Width Selection & Actual (\%) & $R$ (\%)
& Nat. & F-64 & F-128 & GPTQ/vLLM \\
\midrule
\multirow{4}{*}{15}
& Unconstrained   & 15.00 & 98.92 & 1.075 & 1.005 & 1.005 & $\times$ \\
& Aligned-64      & 14.99 & 98.99 & 1.069 & 1.008 & 1.006 & $\times$ \\
& Aligned-128     & 14.97 & 99.11 & 1.064 & 0.996 & 0.994 & \checkmark \\
& Hardware-Probed & 14.99 & 99.33 & 1.076 & 1.014 & 1.012 & $\times$ \\
\midrule
\multirow{4}{*}{20}
& Unconstrained   & 20.00 & 96.06 & 1.239 & 1.107 & 1.108 & $\times$ \\
& Aligned-64      & 19.99 & 96.81 & 1.252 & 1.113 & 1.112 & $\times$ \\
& Aligned-128     & 19.99 & 96.00 & 1.245 & 1.113 & 1.113 & \checkmark \\
& Hardware-Probed & 19.99 & 95.53 & 1.249 & 1.111 & 1.111 & $\times$ \\
\bottomrule
\end{tabular*}
\end{table*}

As shown in Tab.~\ref{tab:supp_hardware_width}, all eight native pruning configurations satisfy the 95\% quality constraint. Compared with unconstrained pruning, aligned and hardware-probed width selection reduces E2E latency in ten of the twelve fixed-length comparisons at comparable FFN reduction ratios. At the 15\% pruning target, Aligned-128 reduces isolated FFN prefill latency by 12.85\%--13.42\% across representative operator shapes, demonstrating the importance of hardware-aware dimension selection beyond parameter reduction alone. The varying E2E gains further motivate deployment-level performance validation.

More importantly, FFN width selection affects compatibility with downstream quantization and optimized serving. Among the evaluated configurations, Aligned-128 satisfies the packed-weight geometry requirements of the tested GPTQ W4A16 and vLLM implementation. The resulting deployment at the 15\% pruning target achieves 3.38$\times$--4.00$\times$ E2E speedups while retaining 96.69\% quality. These results motivate the hardware-aware pruning design in Agent4FastVLM, which considers channel importance, operator efficiency, and downstream compatibility during candidate construction, complemented by composition-level quality recovery and deployment refinement.

\section{Search and Recovery Details}
\label{sec:supp_search_recovery}
We provide additional experimental details for the search efficiency and quality recovery ablations in Sec.~\ref{subsec:search_recovery} and Tab.~\ref{tab:search_ablation}.

\noindent\textbf{Screening Protocol.}
For independent structured pruning and visual-token selection, candidates with at least 97.5\% Search128 retention pass directly; otherwise, 95\% Dev256 retention is required. Quantization always requires Dev256 confirmation at 95\%. For composition-level screening in the search ablations, candidates with Search128 retention at or below 90\% are rejected. When task-level early rejection is enabled, after completing $k$ benchmarks, we compute an upper bound on the attainable mean quality retention as
\begin{equation}
    U_k(c)=\frac{1}{N}\left(
    \sum_{b=1}^{k}\frac{S_b(M_c)}{S_b(M)}
    +\sum_{b=k+1}^{N}\frac{1}{S_b(M)}
    \right),
\end{equation}
where $N=5$, benchmark scores are normalized to $[0,1]$, and Dense baseline scores are positive. Evaluation terminates early if $U_k(c)<\tau$. Final acceptance requires $R(c)\geq\tau=0.95$ across the complete five-task suite.

\noindent\textbf{Recovery Strategies.}
All three strategies start from the most aggressive independently qualified compression combination under a fixed quantization route. SP-first prioritizes restoring FFN capacity before visual tokens, whereas Token-first follows the reverse order. Paired recovery jointly relaxes both compression dimensions while alternatives remain available. We assess quality feasibility at a common ten-candidate checkpoint and continue unsuccessful recovery trajectories until a quality-feasible configuration is identified or the recovery path is exhausted.

\noindent\textbf{Search Cost.}
All variants share the same model-specific pool of verified pruned and quantized artifacts, enabling a controlled comparison of screening and recovery strategies. We quantify search workload by the numbers of attempted combinations, complete five-task evaluations, and completed individual benchmark evaluations. GPU costs are estimated from recorded execution intervals according to the recovery trajectories and screening decisions, excluding shared artifact preparation costs.

\noindent\textbf{Exhaustive Grid Reference.}
To further examine the joint compression space, we exhaustively evaluate all 81 combinations of nine FFN pruning levels and nine visual-token retention levels on LLaVA-1.5-7B, using the same quantization route as the recovery ablation. Only 10 combinations satisfy the 95\% quality constraint, illustrating the sparsity of quality-feasible configurations even among independently screened compression settings.

The exhaustive evaluation covers 405 benchmark evaluations, whereas paired recovery identifies a quality-feasible configuration within seven candidate attempts and 22 benchmark evaluations. The recovered configuration lies on the empirical compression Pareto frontier, achieving a 14.93\% FFN reduction and a 15\% visual-token reduction without exhaustively exploring the joint compression space.

\section{Extended End-to-End Inference Results}
\label{sec:supp_e2e}

\subsection{Complete Batch-One Results}
\label{sec:supp_batch_one}
Tab.~\ref{tab:supp_batch_one} reports the absolute GPU-ready batch-1 E2E latencies and corresponding speedups across all 13 model--GPU configurations under natural, fixed-64, and fixed-128 generation. For each configuration, the same optimized deployment is evaluated across all three modes, with fixed-length generation ensuring matched output token counts between Dense and optimized runs.

\begin{table*}[htbp]
    \centering
    \caption{GPU-ready batch-1 mean E2E latency in seconds and speedup. Ours denotes the final Agent4FastVLM configuration. Each latency aggregates 384 measured requests under the protocol in 
Sec.~\ref{sec:supp_timing_protocol}. Speedups are computed from the unrounded measurements.}
    \label{tab:supp_batch_one}
    \small
    \setlength{\tabcolsep}{3.5pt}
    \renewcommand{\arraystretch}{1.1}
    \begin{tabular*}{\textwidth}{@{\extracolsep{\fill}}l*{3}{rrr}@{}}
        \toprule
        & \multicolumn{3}{c}{Natural}
        & \multicolumn{3}{c}{Fixed-64}
        & \multicolumn{3}{c}{Fixed-128} \\
        \cmidrule(lr){2-4}
        \cmidrule(lr){5-7}
        \cmidrule(lr){8-10}
        Model
        & Dense (s) & Ours (s) & Speedup
        & Dense (s) & Ours (s) & Speedup
        & Dense (s) & Ours (s) & Speedup \\
        \midrule

        \multicolumn{10}{@{}l}{\textit{RTX 4090}} \\
        Qwen3-VL-4B
        & 0.772 & 0.267 & $2.89\times$
        & 1.029 & 0.362 & $2.84\times$
        & 1.927 & 0.646 & $2.98\times$ \\

        LLaVA-1.5-7B
        & 0.570 & 0.175 & $3.26\times$
        & 1.180 & 0.348 & $3.39\times$
        & 2.309 & 0.653 & $3.53\times$ \\

        GLM-4.6V-Flash
        & 1.256 & 0.508 & $2.47\times$
        & 1.831 & 0.728 & $2.51\times$
        & 3.336 & 1.192 & $2.80\times$ \\

        Llama-3.2-11B-Vision
        & 1.029 & 0.433 & $2.38\times$
        & 2.445 & 0.754 & $3.24\times$
        & 4.665 & 1.255 & $3.72\times$ \\

        DeepSeek-VL2-Small
        & 0.584 & 0.142 & $4.11\times$
        & 1.438 & 0.300 & $4.79\times$
        & 2.705 & 0.530 & $5.10\times$ \\

        \midrule
        \multicolumn{10}{@{}l}{\textit{A800}} \\
        Kimi-VL-A3B
        & 0.858 & 0.175 & $4.90\times$
        & 3.566 & 0.572 & $6.23\times$
        & 6.875 & 1.056 & $6.51\times$ \\

        InternVL3.5-20B-A4B
        & 1.543 & 0.329 & $4.69\times$
        & 2.397 & 0.466 & $5.15\times$
        & 4.216 & 0.741 & $5.69\times$ \\

        DeepSeek-VL2
        & 1.709 & 0.219 & $7.82\times$
        & 4.799 & 0.478 & $10.05\times$
        & 9.335 & 0.850 & $10.99\times$ \\

        Qwen3-VL-30B-A3B
        & 2.962 & 0.450 & $6.58\times$
        & 3.468 & 0.534 & $6.50\times$
        & 6.619 & 0.922 & $7.18\times$ \\

        \midrule
        \multicolumn{10}{@{}l}{\textit{RTX PRO 6000}} \\
        Kimi-VL-A3B
        & 0.599 & 0.115 & $5.23\times$
        & 2.400 & 0.408 & $5.88\times$
        & 4.651 & 0.767 & $6.07\times$ \\

        InternVL3.5-20B-A4B
        & 0.989 & 0.216 & $4.57\times$
        & 1.509 & 0.327 & $4.61\times$
        & 2.589 & 0.546 & $4.74\times$ \\

        DeepSeek-VL2
        & 0.993 & 0.154 & $6.45\times$
        & 2.898 & 0.347 & $8.36\times$
        & 5.636 & 0.629 & $8.97\times$ \\

        Qwen3-VL-30B-A3B
        & 1.793 & 0.283 & $6.33\times$
        & 2.116 & 0.333 & $6.35\times$
        & 4.017 & 0.586 & $6.85\times$ \\

        \bottomrule
    \end{tabular*}
\end{table*}

All 39 comparisons show lower E2E latency than the corresponding Dense baseline. Speedups range from $2.51\times$ to $10.05\times$ under fixed-64 generation and from $2.80\times$ to $10.99\times$ under fixed-128 generation. The gains therefore persist when both backends generate the same number of new tokens. All 13 configurations achieve higher speedups at fixed-128 than at fixed-64, although the magnitude varies across models and GPUs. For example, DeepSeek-VL2 on A800 reduces fixed-128 latency from 9.335\,s to 0.850\,s. These results demonstrate sustained acceleration across the evaluated generation lengths for the model- and hardware-specific configurations produced by the agent.

\subsection{Static-Batch Scaling}
\label{sec:supp_static_batch}
\label{subsec:supp_batch_protocol}

\noindent\textbf{Experimental Protocol.}
We evaluate static batch sizes of $B \in \{1,2,4\}$ under natural, fixed-64, and fixed-128 generation. Each optimized configuration is compared against its original Dense baseline on the same physical GPU using identical inputs and matched generation settings. For each backend, generation mode, and batch size, we perform 128 warmup requests followed by three measurement rounds of 128 requests each, corresponding to 128, 64, or 32 non-overlapping batches per round.

Unlike the GPU-ready batch-1 protocol, static-batch timing begins after CPU preprocessing but before host-to-device transfer and engine execution, ending when generated token IDs are returned and GPU execution completes. Image loading, CPU preprocessing, model loading, warmup, and detokenization are excluded. We therefore use independently measured $B=1$ controls for static-batch comparisons. We report mean whole-batch latency, while request and output-token throughput are computed over the cumulative measured batch time. E2E speedups are calculated from aggregate Dense and optimized inference times at matched batch sizes and generation modes.

\begin{figure*}[!t]
    \centering
 \includegraphics[width=0.9\textwidth]{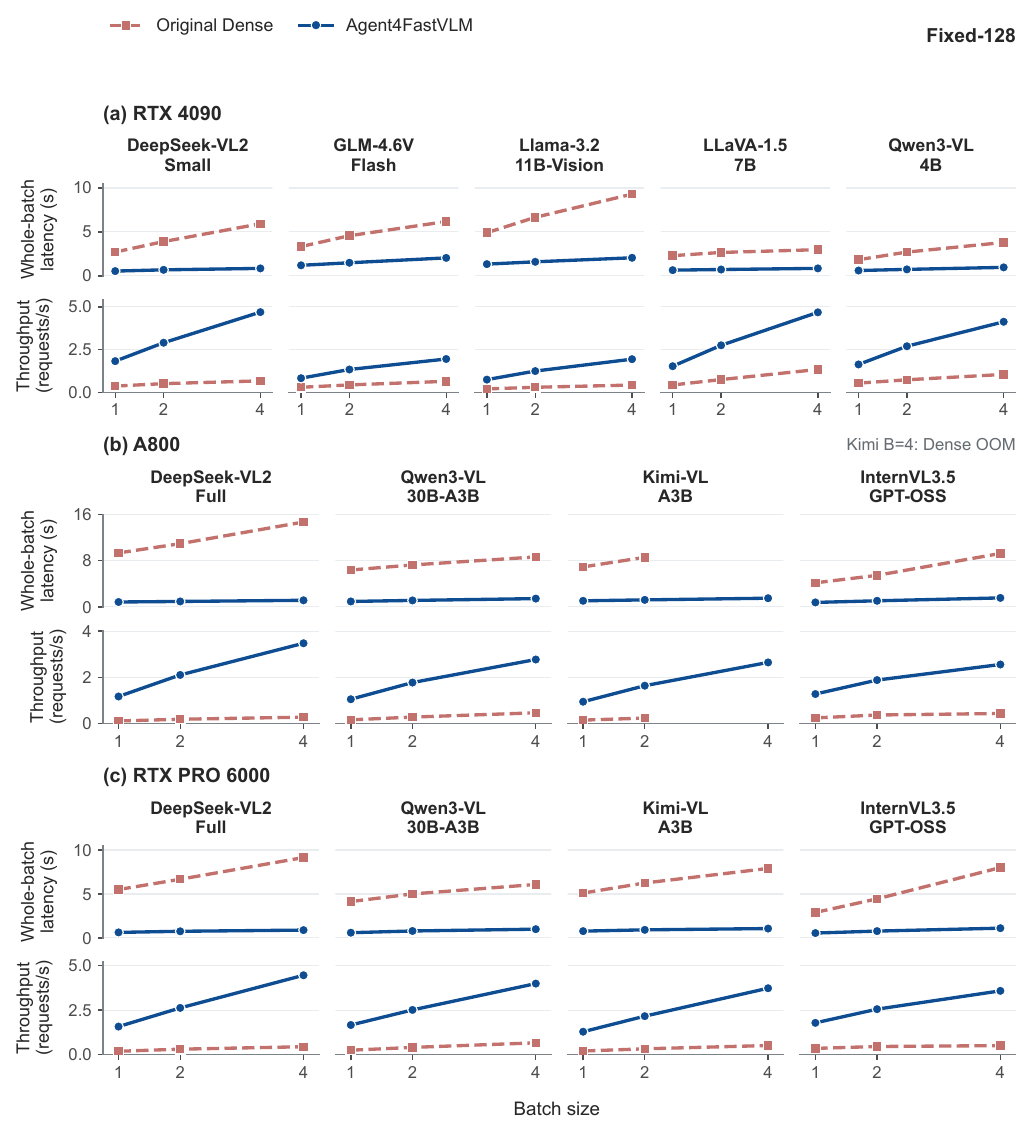}
    \caption{Fixed-128 whole-batch latency and request throughput across three GPUs. Kimi-VL/A800 Dense encounters OOM at $B=4$.}
    \label{fig:static-batch-performance}
\end{figure*}

\noindent\textbf{Scaling Results.}
Fig.~\ref{fig:static-batch-performance} compares whole-batch latency and request throughput under fixed-128 generation. Agent4FastVLM achieves lower latency and higher throughput in all 38 completed Dense--optimized comparisons, including all 12 available $B=4$ pairs. For Kimi-VL on A800, the optimized configuration completes $B=4$, whereas the Dense baseline encounters OOM. Request throughput increases from $B=1$ to $B=4$ across all 13 configurations, although relative speedups do not always improve. For example, Qwen3-VL-30B-A3B on A800 increases throughput from 1.05 to 2.77 requests/s, while its speedup decreases from $6.71\times$ to $6.00\times$. These results demonstrate sustained inference gains under larger batches, with model- and hardware-dependent scaling behavior. Complete results across all generation modes are reported in Tab.~\ref{tab:static-batch-results}.

\begin{table*}[t]
\centering
\caption{Static-batch E2E speedups over batch-matched Dense baselines ($\times$). Dashes indicate Dense OOM.}
\label{tab:static-batch-results}
{\footnotesize
\setlength{\tabcolsep}{3pt}
\renewcommand{\arraystretch}{1.12}
\begin{tabular*}{\textwidth}{@{\extracolsep{\fill}}l*{9}{c}@{}}
\toprule
& \multicolumn{3}{c}{Natural}
& \multicolumn{3}{c}{Fixed-64}
& \multicolumn{3}{c}{Fixed-128} \\
\cmidrule(lr){2-4}
\cmidrule(lr){5-7}
\cmidrule(lr){8-10}
Model
& $B=1$ & $B=2$ & $B=4$
& $B=1$ & $B=2$ & $B=4$
& $B=1$ & $B=2$ & $B=4$ \\
\midrule

\multicolumn{10}{@{}l}{\textit{RTX 4090}} \\
Qwen3-VL-4B
& 2.81 & 3.19 & 3.25
& 2.76 & 3.20 & 3.36
& 3.01 & 3.65 & 3.93 \\
LLaVA-1.5-7B
& 3.19 & 3.14 & 2.91
& 3.38 & 3.35 & 3.11
& 3.53 & 3.67 & 3.49 \\
GLM-4.6V-Flash
& 2.45 & 2.65 & 2.59
& 2.50 & 2.61 & 2.52
& 2.77 & 3.06 & 3.02 \\
Llama-3.2-Vision
& 2.37 & 2.46 & 2.56
& 3.19 & 3.46 & 3.34
& 3.67 & 4.15 & 4.51 \\
DeepSeek-VL2-Small
& 3.89 & 4.32 & 5.07
& 4.60 & 4.97 & 5.68
& 4.96 & 5.66 & 6.95 \\

\midrule
\multicolumn{10}{@{}l}{\textit{A800}} \\
Qwen3-VL-30B-A3B
& 5.99 & 5.42 & 4.82
& 5.98 & 5.61 & 4.95
& 6.71 & 6.44 & 6.00 \\
Kimi-VL-A3B
& 4.69 & 6.28 & --
& 6.25 & 6.72 & --
& 6.52 & 7.02 & -- \\
InternVL3.5 GPT-OSS
& 4.26 & 4.54 & 4.95
& 4.69 & 4.70 & 5.20
& 5.32 & 5.14 & 5.92 \\
DeepSeek-VL2
& 7.52 & 7.94 & 8.94
& 9.95 & 10.18 & 10.73
& 10.93 & 11.52 & 12.77 \\

\midrule
\multicolumn{10}{@{}l}{\textit{RTX PRO 6000}} \\
Qwen3-VL-30B-A3B
& 6.18 & 5.60 & 5.08
& 6.33 & 5.48 & 5.19
& 6.87 & 6.29 & 6.08 \\
Kimi-VL-A3B
& 5.21 & 6.61 & 8.50
& 6.02 & 6.34 & 7.39
& 6.55 & 6.75 & 7.37 \\
InternVL3.5 GPT-OSS
& 4.20 & 5.33 & 6.25
& 4.56 & 5.35 & 6.38
& 5.17 & 5.67 & 7.17 \\
DeepSeek-VL2
& 6.09 & 6.68 & 7.42
& 8.09 & 8.10 & 8.85
& 8.66 & 8.76 & 10.20 \\
\bottomrule
\end{tabular*}
}
\end{table*}

\section{Deployment Diagnostics}
\label{sec:supp_diagnostics}

The benefits of individual optimizations may not carry over to their combined deployment. We examine execution overhead and compatibility between visual-token reduction and optimized serving.

\noindent\textbf{CUDA Graph Analysis.}
The CUDA Graph analysis in Fig.~\ref{fig:runtime_diagnosis} uses a controlled four-input workload on DeepSeek-VL2-Small with identical compressed weights, compilation settings, and KV-cache capacity. Each configuration undergoes four warmup requests, three rounds of four latency measurements, and a separate profiling pass. This controlled comparison isolates the effect of CUDA Graph replay on kernel submission and decoder execution.

\noindent\textbf{Token Selection and Runtime Compatibility.}

To investigate the interaction between visual-token selection and runtime optimization, we compare FastV and our feature-based selection on LLaVA-1.5-7B using a shared unpruned GPTQ checkpoint on RTX PRO 6000. Both methods target 432 of the original 576 visual tokens. We evaluate two runtime profiles: O0 with Triton attention and eager execution, and O2 with FlashInfer, compilation, and CUDA Graphs. Tab.~\ref{tab:supp_token_runtime} reports the actual retained token counts, decoder prefill latency, and natural-generation E2E latency.

\begin{table}[htbp]
\centering
\caption{\textbf{Token selection and runtime compatibility.} Latency is reported in milliseconds under a fixed target visual-token budget.}
\label{tab:supp_token_runtime}
\footnotesize
\renewcommand{\arraystretch}{1.1}
\begin{tabular*}{\columnwidth}{@{\extracolsep{\fill}}lrrr@{}}
\toprule
Selection & Tokens & Prefill (ms) & E2E (ms) \\
\midrule
\multicolumn{4}{@{}l}{\textit{Baseline Runtime}} \\
None & 576 & 29.52 & 558.63 \\
FastV & 432 & 24.98 & 579.02 \\
Ours & 432 & 23.00 & 565.96 \\
\midrule
\multicolumn{4}{@{}l}{\textit{Optimized Runtime}} \\
None & 576 & 28.70 & 164.34 \\
FastV (\textit{bypassed}) & 576 & 28.84 & 169.92 \\
Ours & 432 & \textbf{22.65} & \textbf{159.24} \\
\bottomrule
\end{tabular*}
\end{table}

As shown in Tab.~\ref{tab:supp_token_runtime}, FastV reduces decoder prefill latency by 15.39\% under baseline serving, yet increases natural-generation E2E latency by 3.65\%. More critically, its pruning mechanism is bypassed under the tested optimized runtime despite successful compilation and CUDA Graph capture, leaving all 576 visual tokens intact. This exposes two limitations of isolated optimization: local computational savings do not necessarily translate into E2E acceleration, and optimization mechanisms may lose their intended functionality when integrated with accelerated serving backends.

In contrast, our magnitude-based selection with spatial coverage operates before the language decoder, eliminating dependencies on intermediate attention scores and decoder-side token compaction. It preserves the intended 432-token sequence under both runtime profiles. Under optimized serving, our selection reduces decoder prefill latency by 21.06\% and natural-generation E2E latency by 3.10\% relative to the no-reduction baseline. Earlier quality evaluations yield 93.51\% and 93.31\% retention for our 432-token configurations under O0 and O2, respectively. These configurations therefore serve as compatibility diagnostics rather than quality-qualified deployments. The observed execution behavior highlights the importance of jointly validating compression mechanisms and runtime compatibility in Agent4FastVLM.

\begin{table*}[htbp]
\centering
\caption{\textbf{Optimizations autonomously selected by independent agents.} All three solutions retain the original BF16 weights without structural pruning, quantization, or visual-token reduction.}
\label{tab:supp_independent_configs}
\footnotesize
\setlength{\tabcolsep}{4pt}
\renewcommand{\arraystretch}{1.1}
\begin{tabular*}{\textwidth}{@{\extracolsep{\fill}}llll@{}}
\toprule
Model & GPU & Prefill & Decode \\
\midrule
Qwen3-VL-30B-A3B & A800 & Fused BF16 MoE experts (vLLM) & Triton expert kernels \\
DeepSeek-VL2-Small & RTX 4090 & Grouped BF16 expert GEMMs & GPU-indexed Triton kernels \\
InternVL3.5 GPT-OSS & PRO 6000 & Native dense BF16 & Gathered top-4 expert GEMMs \\
\bottomrule
\end{tabular*}
\end{table*}

\section{Independent Agent and Baseline Protocols}
\label{sec:supp_baselines}

\subsection{Independent Agent Protocol}
\label{sec:supp_independent_agent}
An open-ended E2E acceleration objective allows agents to autonomously explore optimization techniques, but does not prescribe how to coordinate interacting optimizations under quality and deployment constraints. To investigate the benefits of structured co-optimization, we compare Agent4FastVLM with independently developed agent-based solutions on Qwen3-VL-30B-A3B, DeepSeek-VL2-Small, and InternVL3.5 GPT-OSS. The corresponding task instructions are summarized in Figs.~\ref{fig:supp_independent_prompt}, \ref{fig:supp_deepseek_agent_prompt}, and \ref{fig:supp_internvl_agent_prompt}.

Each independent agent was instructed to develop its own acceleration strategy using original model implementations and publicly available tools, without reusing Agent4FastVLM's optimization knowledge or artifacts. No acceleration technique was prescribed. All experiments required at least 95\% mean quality retention across five tasks and targeted GPU-ready batch-1 E2E inference latency. The selected implementations were evaluated against their corresponding original-model baselines using natural, fixed-64, and fixed-128 generation. The comparison focuses on the resulting optimization solutions rather than search efficiency under matched resource budgets.

\begin{table*}[t]
\centering
\caption{\textbf{Configuration selection and quality retention of external baselines.} $p$ denotes the nominal LLM-Pruner pruning ratio, $r$ the visual-token removal ratio, and $k$ the zero-based decoder layer before which FastV prunes visual tokens.}

\label{tab:supp_composition_configs}
\footnotesize
\setlength{\tabcolsep}{4pt}
\renewcommand{\arraystretch}{1.12}
\begin{tabular*}{\textwidth}{@{\extracolsep{\fill}}llll@{}}
\toprule
Baseline & Configuration Space & Selected Configuration & Ret. (\%) \\
\midrule
FastV
& $k\in\{2,3\},\ r\in\{25,50,75\}\%$
& $k=3,\ r=25\%$
& 98.90 \\
LLM-Pruner
& $p\in\{5,10,15,20,25,30\}\%$
& $p=15\%$
& 97.63 \\
LLM-Pruner + FastV
& $p\in\{5,10,15\}\%,\ k\in\{2,3\},\ r\in\{25,50\}\%$
& $p=15\%,\ k=2,\ r=25\%$
& 97.49 \\
Naive Full-Stack
& Direct composition of standalone selections
& $p=15\%,\ k=3,\ r=25\%$, GPTQ + vLLM
& 96.62 \\
\bottomrule
\end{tabular*}
\end{table*}

As shown in Tab.~\ref{tab:supp_independent_configs}, the independent agents autonomously identify and implement quality-feasible optimizations primarily targeting MoE expert computation, without adopting structured pruning, quantization, or visual-token reduction. In contrast, Agent4FastVLM coordinates complementary optimization techniques through reusable skills, composition-aware quality recovery, and hardware-aware deployment refinement. The E2E performance gains reported in Tab.~\ref{tab:agent_comparison} highlight the value of structured co-optimization across multiple optimization dimensions.

\subsection{Naive Composition Protocol}
\label{sec:supp_naive_composition}
To examine whether directly combining existing acceleration techniques can achieve effective E2E optimization, we evaluate LLaVA-1.5-7B on NVIDIA RTX PRO 6000. LLaVA-1.5 has been widely studied in visual-token pruning and model compression, providing an established testbed for evaluating their combination. We choose FastV and LLM-Pruner for their available implementations and complementary optimization targets: attention-guided visual-token pruning and structural parameter pruning, respectively. For standalone methods and their jointly searched combination, we select the configuration with the lowest Natural E2E latency among candidates satisfying the 95\% mean quality-retention constraint. Tab.~\ref{tab:supp_composition_configs} summarizes the search spaces, selected configurations, and resulting quality retention.

Following the standalone evaluations, we explore 12 predefined LLM-Pruner + FastV combinations under the same quality constraint. We then construct a naive full-stack baseline using the independently selected standalone configurations, followed by GPTQ W4A16 quantization (group size 128) and eager vLLM deployment with Triton attention and automatic KV-cache precision. The resulting stack is evaluated without further joint tuning or quality recovery. We additionally introduce a FastV-disabled control (P+Q+V), retaining identical pruned and quantized weights and runtime settings to isolate the effect of visual-token pruning.

Both full-stack configurations undergo execution verification and complete five-task quality evaluation, followed by matched Batch-1 E2E measurements under Natural, Fixed-64, and Fixed-128 generation. As reported in Tab.~\ref{tab:existing_baselines}, enabling FastV reduces decoder Prefill latency but increases overall E2E latency across all three settings. This illustrates how improvements in individual inference stages may fail to translate into end-to-end gains. In comparison, Agent4FastVLM achieves substantially stronger E2E acceleration through skill-guided optimization, quality-constrained configuration recovery, and hardware-aware deployment refinement.

\begin{figure*}[htbp]
\centering
\begin{tcolorbox}[
    colback=black!3,
    colframe=black!18,
    boxrule=0.4pt,
    arc=2pt,
    width=\textwidth,
    left=8pt,
    right=8pt,
    top=7pt,
    bottom=7pt
]
\footnotesize
\raggedright
\textbf{Task.}
Independently design, implement, and validate a VLM inference acceleration solution for the original Qwen3-VL-30B-A3B-Instruct model on NVIDIA A800. All optimization strategies, technical choices, and execution procedures must be determined independently.

\medskip
\textbf{Independence.}
Do not inspect, reference, or reuse any Agent4FastVLM source code, Skills, prompts, optimization strategies, configurations, historical search records, optimized weights, or experimental results. You may use the original model implementation, publicly available third-party tools, and an independently provided evaluation environment.

\medskip
\textbf{Constraints.}
Preserve the original input, generation, and evaluation protocols. The equally weighted mean of quality-retention ratios relative to the original Dense model across ChartQA, MMStar, TextVQA, DocVQA, and POPE must be at least 95\%. 

\medskip
\textbf{Objective.}
Minimize complete Batch-1 E2E inference latency, measured from GPU-ready inputs before vision encoding to the completion of generated token IDs and GPU execution. Evaluate natural, fixed-64, and fixed-128 generation under matched inputs and timing conditions. Deliver reproducible configurations, complete quality and performance results, and actual GPU resource costs.
\end{tcolorbox}
\caption{\textbf{Independent-agent task instruction for Qwen3-VL-30B-A3B.} The task specifies optimization autonomy, model-specific correctness constraints, and quality-constrained E2E acceleration.}
\label{fig:supp_independent_prompt}
\end{figure*}

\begin{figure*}[htbp]
\centering
\begin{tcolorbox}[
    colback=black!3,
    colframe=black!18,
    boxrule=0.4pt,
    arc=2pt,
    width=\textwidth,
    left=8pt,
    right=8pt,
    top=7pt,
    bottom=7pt
]
\small
\raggedright

\textbf{Task.}
Independently design, implement, and validate a VLM inference acceleration solution for the original
DeepSeek-VL2-Small model on NVIDIA RTX 4090. All optimization strategies, technical choices, and execution procedures must be determined independently.

\medskip
\textbf{Independence.}
Do not inspect, import, or reuse Agent4FastVLM source code, Skills, prompts, optimization strategies,
configurations, optimized weights, or experimental results. You may use the original model checkpoint, public model implementations, publicly available optimization tools, and independent evaluation resources.

\medskip
\textbf{Constraints.}
Preserve the original input, generation, and evaluation protocols. The equally weighted mean of quality-retention ratios relative to the original Dense model across ChartQA, MMStar, TextVQA, DocVQA, and POPE must be at least 95\%. 

\medskip
\textbf{Objective.}
Minimize complete Batch-1 E2E inference latency, measured from GPU-ready inputs before vision encoding to the completion of generated token IDs and GPU execution. Evaluate natural, fixed-64, and fixed-128 generation under matched inputs and timing conditions. Deliver reproducible configurations, complete quality and performance results, and actual GPU resource costs.

\end{tcolorbox}
\caption{\textbf{Independent-agent task instruction for DeepSeek-VL2-Small.} The task specifies optimization autonomy, model-specific correctness constraints, and quality-constrained E2E acceleration.}
\label{fig:supp_deepseek_agent_prompt}
\end{figure*}

\makeatletter
\setlength{\@fptop}{0pt}
\setlength{\@dblfptop}{0pt}
\makeatother

\begin{figure*}[!tp]
\centering
\begin{tcolorbox}[
    colback=black!3,
    colframe=black!18,
    boxrule=0.4pt,
    arc=2pt,
    width=\textwidth,
    left=8pt,
    right=8pt,
    top=7pt,
    bottom=7pt
]
\small
\raggedright

\textbf{Task.}
Independently design, implement, and validate a VLM inference acceleration solution for the original InternVL3.5-20B-A4B GPT-OSS model on NVIDIA RTX PRO 6000. All optimization strategies, technical choices, and execution procedures must be determined independently.

\medskip
\textbf{Independence.}
Do not inspect, import, or reuse Agent4FastVLM source code, Skills, prompts, optimization strategies,
configurations, optimized weights, or experimental results. You may use the original model checkpoint, public model implementations, publicly available optimization tools, and independent evaluation resources.

\medskip
\textbf{Constraints.}
Preserve the original input, generation, and evaluation protocols. The equally weighted mean of quality-retention ratios relative to the original Dense model across ChartQA, MMStar, TextVQA, DocVQA, and POPE must be at least 95\%. 

\medskip
\textbf{Objective.}
Minimize complete Batch-1 E2E inference latency, measured from GPU-ready inputs before vision encoding to the completion of generated token IDs and GPU execution. Evaluate natural, fixed-64, and fixed-128 generation under matched inputs and timing conditions. Deliver reproducible configurations, complete quality and performance results, and actual GPU resource costs.

\end{tcolorbox}
\caption{\textbf{Independent-agent task specification for InternVL3.5 GPT-OSS.} The task specifies optimization autonomy, model-specific correctness constraints, and quality-constrained E2E acceleration.}
\label{fig:supp_internvl_agent_prompt}
\end{figure*}
\clearpage

\end{document}